\documentclass{article}
\pdfoutput=1
\usepackage{iclr2027_conference,times}
\usepackage[T1]{fontenc}
\usepackage[english]{babel}
\usepackage{microtype}
\usepackage{courier,marvosym,graphicx,xcolor}
\usepackage{mathtools,amssymb,amsthm}
\usepackage{booktabs,multirow,array,wrapfig,needspace,placeins}
\usepackage[font=small,labelfont=bf]{caption}
\usepackage[shortlabels]{enumitem}
\usepackage{algorithm}
\usepackage[endLComment=,italicComments=false]{algpseudocodex}
\definecolor{oursaccent}{HTML}{33569B}
\definecolor{refpurple}{HTML}{5944A6}
\usepackage[colorlinks=true,linkcolor=refpurple,urlcolor=refpurple,citecolor=refpurple,breaklinks]{hyperref}
\usepackage[capitalise,nameinlink]{cleveref}
\numberwithin{equation}{section}
\iclrfinalcopy
\hypersetup{pdftitle={DS-GRPO: Noise-Space Adaptation of Diffusion Policies with Action-Space Verification},pdfauthor={Siqiao Huang, Qingxin Wang, Wentao Zhang, Guanqi He, Guanchen Chu, Yulin Zhang, Hang Zhao}}
\title{\fontsize{17}{19}\selectfont\raggedright DS-GRPO: Noise-Space Adaptation of Diffusion\\Policies with Action-Space Verification}
\author{Siqiao Huang\textsuperscript{1}, Qingxin Wang\textsuperscript{1,2}, Wentao Zhang\textsuperscript{3}, Guanqi He\textsuperscript{1},\\
  \textbf{Guanchen Chu\textsuperscript{1}, Yulin Zhang\textsuperscript{4}, Hang Zhao\textsuperscript{1\Letter}}\\[2pt]
  \makebox[215pt][l]{\textsuperscript{1}Tsinghua University}\textsuperscript{2}Tianjin University\\
  \makebox[215pt][l]{\textsuperscript{3}Southern University of Science and Technology}\textsuperscript{4}ShanghaiTech University}

\begin{document}
\maketitle
\lhead{Preprint}
\setlength{\textfloatsep}{13pt plus 2pt minus 2pt}
\setlength{\intextsep}{10pt plus 2pt minus 2pt}
\setlength{\parskip}{4.5pt plus 0.4pt minus 0.5pt}
\begin{abstract}
Diffusion steering adapts a pretrained generative policy without altering its weights: a small steering policy selects the initial noise of the frozen sampler, reweighting the base policy's behaviors within their support. Yet the signals one could adapt to, e.g., a demonstration, a success, a distance to a target, are all only verifiable in action space, while steering optimizes in noise space. Existing methods resolve this mismatch with different trade-offs. Critic-based noise-space RL verifies in action space but pays the cost of exploration and value estimation through environment transitions. Inversion-based steering instead maps demonstrated actions back to noise space, regressing on noise labels rather than minimizing action-space distance. We propose DS-GRPO, combining the benefits of both supervision from demonstrations and direct verification in action space. At each observation, it draws a group of noise samples from the steering policy, decodes them through the frozen sampler, and scores the resulting actions against the demonstration. These scores guide steering-policy updates through group-relative policy gradients. Across simulation and real-world experiments including offline behavior cloning, goal-conditioned behavior cloning, and online DAgger, DS-GRPO matches or outperforms pre-existing steering methods on most tasks, providing a concrete step towards efficient yet effective policy adaptation.

\end{abstract}
\section{Introduction}

Generative control policies \citep{chi2025diffusion, pan2026much}, such as diffusion- and flow-based policies \citep{black2024pi_0}, have largely broadened the capabilities of robot learning. By capturing complex, multimodal action distributions and being robust in high-dimensional input or output spaces, they have become a prevailing paradigm for highly performant policies, as well as a crucial building block for embodied foundation models \citep{black2024pi_0,pi05,ye2026world,barreiros2026careful}. However, as these models get increasingly capable by scaling pretraining data and model parameters \citep{barreiros2026careful}, the cost of adapting these models to new tasks and scenarios also becomes prohibitively high. As a consequence, efficient adaptation methods \citep{ankile2025residual, xu2026rl, su2026rfs} have garnered increasing attention.

One prevailing approach for such adaptation is \textit{Diffusion Steering} \citep{wagenmaker2025steering,patil2026you,seo2026stressdream}. Instead of directly altering the weights of a pretrained policy $\pi_{\mathrm{base}}: \mathcal{S} \times \mathcal{W} \to \mathcal{A}$, it learns a steering policy $\pi^\mathcal{W}$ that adjusts the latent noise the base policy takes in. This essentially serves as a reweighting of the base policy's distribution, offering adaptation in a \textit{parameter-efficient} and \textit{support-constrained} fashion \citep{yu2026support}. 

However, there lies a conflict that every steering method has to resolve. Steering policies \textit{optimize} within the \emph{noise space} of the frozen sampler, but every signal one could
adapt to, e.g., an expert demonstration, a success flag, a distance to a target, is only \textit{verifiable} in \emph{action space}. Prior works resolve this tension in one of two ways. One line keeps the objective in
action space and pays for it with reinforcement learning: the steered policy is rolled out, the environment scores the result, and a critic carries the score back to noise space \citep{wagenmaker2025steering,su2026rfs}.
While it maintains direct verification in action space, it comes at the cost of a relatively large number of environment transitions, since accurate value propagation and policy extraction require sufficient data coverage \citep{chen2019information, du2019good}. The learning signal comes solely from environment rewards during rollouts, whereas dense supervision from demonstrations is often neglected.

The other line learns from dense supervision by inverting demonstrations through the sampler into noise labels,
and fitting the steering policy to these noise labels \citep{tang2026improving, murray2026flowdagger, lu2026unified}. While this enables learning from demonstrations, it minimizes Euclidean
distance in noise space rather than action space, which may lead to
suboptimal action-space fitting. Furthermore, it induces additional problems. First, the regression targets the
conditional mean of the labels, and wherever the inverted labels are
multimodal, the mean maps to an action that is not necessarily close to the expert output. Inverting a learned sampler generally requires numerical approximation, and an exact preimage may not exist \citep{murray2026flowdagger}.

\begin{figure}[t]
    \centering
    \includegraphics[width=\linewidth]{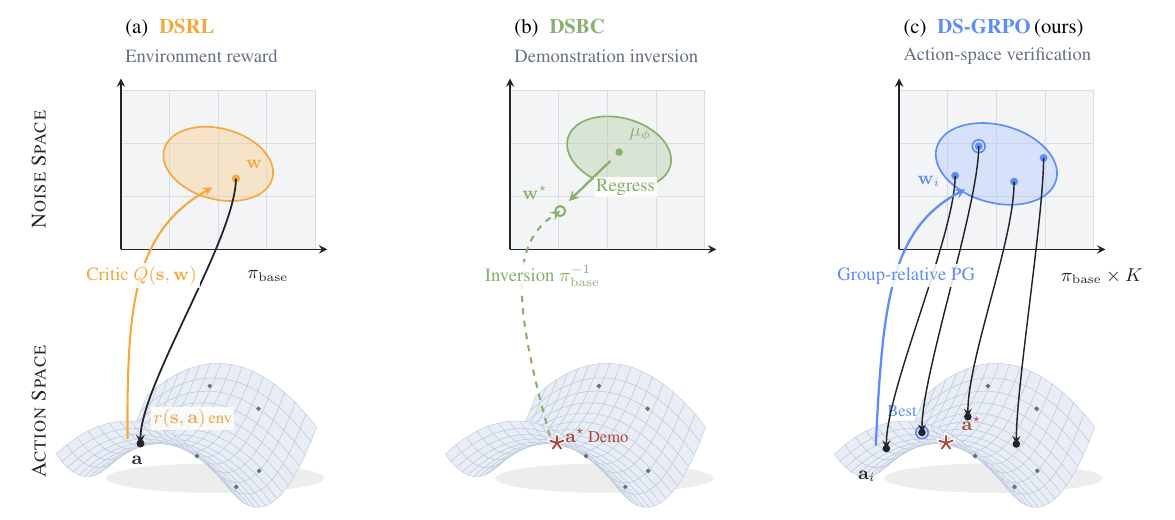}
    \caption{\small Three ways to train a noise-space steering policy.
    \emph{(a)} DSRL: environment reward, carried back by a critic over the
    noise. \emph{(b)} DSBC: approximate inversion gives a noise label
    used as the regression target. \emph{(c)} DS-GRPO decodes $K$ sampled noises through
    the frozen $\pi_{\mathrm{base}}$ and scores them against the
    demonstration $\mathbf{a}^\star$. The highlighted best candidate is illustrative. The update uses all candidates in each retained group (\cref{app:impl}).}
    \label{fig:teaser}
\end{figure}

We introduce \textbf{DS-GRPO} to combine action-space verification with dense supervision from demonstrations. The key idea is to \emph{treat demonstrations as action-space verifiers}, where policy proposals can be scored and ranked based on their distance to the expert action outputs. As shown in \cref{fig:teaser}, at each state we draw a group of noises from the steering policy, decode them through the frozen base policy, score the resulting actions
against the demonstration, and update the steering policy with a
group-relative policy gradient \citep{shao2024deepseekmath}. By tying steering policy updates to demonstration agreement in action space, DS-GRPO avoids the metric mismatch introduced by noise-space regression, while still being able to learn from demonstrations.

Across a diverse set of environments and tasks \citep{liu2023libero, robomimic2021, heo2023furniturebench,ogbench_park2025}, spanning both simulation and the real world, we validate DS-GRPO as an efficient yet highly performant adaptation method. For offline and goal-conditioned behavior cloning, DS-GRPO improves success rates of the base policies across multiple tasks and consistently outperforms DSBC.  For online DAgger, DS-GRPO surpasses FlowDAgger, a pre-existing diffusion steering DAgger method, in final success rate on every task at the same transition budget, while substantially outperforming DSRL on long-horizon assembly tasks. On four real-world dexterous manipulation tasks with two generations of dexterous hands, offline adaptation from human intervention data or a small set of new demonstrations via DS-GRPO achieves the highest observed success rate on all four tasks.

Our contributions are:
\par
\begingroup
\setlength{\parskip}{0pt}
\begin{itemize}[leftmargin=2em,labelsep=0.55em,topsep=3pt,partopsep=0pt,itemsep=2pt,parsep=0pt]
    \item We identify a mismatch at the core of diffusion steering: improvement acts in noise space while verification lands in action space, leading to tradeoffs in prior methods.
    \item We propose \textbf{DS-GRPO}, combining direct action-space verification and dense supervision from expert demonstrations, enabled through group-relative policy gradients.
    \item We evaluate \textbf{DS-GRPO} across multiple tasks and setups in simulation and the real world, showcasing its effectiveness as an efficient yet highly performant adaptation method.
\end{itemize}
\endgroup
\clearpage

\section{Preliminaries}
\label{sec:prelim}

\subsection{Diffusion- and Flow-based Policies}
\label{sec:prelim:flow}

Flow matching \citep{lipman2022flow,liu2022flow} learns a time-dependent velocity
field that transports a simple base distribution to a target distribution. For robotic control \citep{black2024pi_0,chi2025diffusion}, the target is the
conditional distribution of an action chunk $\mathbf{a} \in \mathbb{R}^{H\times
A}$ given an observation $\mathbf{s}$. Given demonstrations $(\mathbf{s}, \mathbf{a}) \sim
\mathcal{D}$, a noise sample $\mathbf{w} \sim \mathcal{N}(\mathbf{0}, \mathbf{I})$ of the same shape, and
$t \sim \mathcal{U}[0,1]$, the interpolant $\mathbf{a}_t = (1-t)\,\mathbf{w} + t\,\mathbf{a}$
is formed and the velocity network is regressed onto the straight-path target:
\begin{equation}
    \mathcal{L}(\theta)
    = \mathbb{E}_{(\mathbf{s},\mathbf{a})\sim\mathcal{D},\; \mathbf{w}\sim\mathcal{N}(0,I),\; t}
      \big\| \mathbf{v}_\theta(\mathbf{a}_t, t, \mathbf{s}) - (\mathbf{a} - \mathbf{w}) \big\|^2 .
    \label{eq:fm}
\end{equation}
At inference, an action is produced by integrating the learned field from the
noise. For flow-based robot policies, this is often done via Euler integration across $N$ steps:
\begin{equation}
    \mathbf{a}^{(k+1)} = \mathbf{a}^{(k)} + \Delta t_k\, \mathbf{v}_\theta\big(\mathbf{a}^{(k)}, t_k, \mathbf{s}\big),
    \qquad \mathbf{a}^{(0)} = \mathbf{w},
    \qquad \mathbf{a} := \mathbf{a}^{(N)} .
    \label{eq:euler}
\end{equation}
The point we rely on is that, once the sampler is fixed, \cref{eq:euler} is a
\emph{deterministic} map from the initial noise to the action. We write it as
\begin{equation}
    \mathbf{a} = \pi_{\mathrm{base}}(\mathbf{s}, \mathbf{w}), \qquad \mathbf{w} \sim \mathcal{N}(\mathbf{0}, \mathbf{I}),
    \label{eq:sampler}
\end{equation}
so that the base policy, as a distribution over actions, is the push-forward
of a standard Gaussian through $\pi_{\mathrm{base}}(\mathbf{s},\cdot)$. Diffusion
policies with a deterministic sampler such as DDIM \citep{song2020denoising} have the same form,
and nothing below depends on which of the two produced the map.

\subsection{Diffusion Steering}
\label{sec:prelim:steering}

Diffusion steering \citep{wagenmaker2025steering} adapts a pretrained
generative policy by reweighting its noise distribution. It replaces the Gaussian in
\cref{eq:sampler} with a learned \emph{Steering Policy} over the noise,
\begin{equation}
    \mathbf{w} \sim \pi^{\mathcal{W}}_\phi(\cdot \mid \mathbf{s}), \qquad
    \mathbf{a} = \pi_{\mathrm{base}}(\mathbf{s}, \mathbf{w}).
    \label{eq:steering}
\end{equation}
The steered policy is the push-forward of $\pi^{\mathcal{W}}_\phi(\cdot\mid \mathbf{s})$
through the same frozen map. Since
$\pi_{\mathrm{base}}(\mathbf{s},\cdot)$ is unchanged, steering only
 \emph{re-weights} the base policy's behaviors and cannot leave their support. The steering policy is typically a small network, parameterized as a Gaussian
$\mathcal{N}\big(\mu_\phi(s), \mathrm{diag}\,\sigma^2_\phi(s)\big)$. 

What distinguishes existing steering methods is the objective that trains
$\pi^{\mathcal{W}}_\phi$. \textbf{RL-based methods} such as DSRL \citep{wagenmaker2025steering} optimize an environment return
through the sampler,
\begin{equation}
    \max_{\phi}\;
    \mathbb{E}\Big[\textstyle\sum_{t} \gamma^{t}\, r(s_t, \mathbf{a}_t)\Big],
    \qquad \mathbf{w}_t \sim \pi^{\mathcal{W}}_\phi(\cdot\mid \mathbf{s}_t),\;
    \mathbf{a}_t = \pi_{\mathrm{base}}(\mathbf{s}_t, \mathbf{w}_t),
    \label{eq:dsrl}
\end{equation}
with an off-policy actor-critic whose critic is defined over the noise,
$Q(\mathbf{s}, \mathbf{w})$, so that the return can be attributed to $\mathbf{w}$ without
differentiating through $\pi_{\mathrm{base}}$.

\textbf{BC-based methods} use demonstrations $(\mathbf{s}, \mathbf{a}^\star)$ and bring them
into noise space by \emph{inverting} the sampler: integrating \cref{eq:euler}
backward from $\mathbf{a}^\star$ (or solving the corresponding fixed-point
problem) yields a noise label $\mathbf{w}^\star$ with $\pi_{\mathrm{base}}(\mathbf{s}, \mathbf{w}^\star)
\approx \mathbf{a}^\star$, onto which the steering policy is regressed,
\begin{equation}
    \mathbf{w}^\star = \mathcal{I}(\mathbf{s}, \mathbf{a}^\star), \qquad
    \min_{\phi}\;
    \mathbb{E}_{(\mathbf{s},\mathbf{a}^\star)}\Big[-\log \pi^{\mathcal{W}}_\phi(\mathbf{w}^\star \mid \mathbf{s})\Big].
    \label{eq:dsbc}
\end{equation}
Here $\mathcal{I}$ denotes the numerical inversion procedure. The steering policy is learned either offline on a fixed dataset \citep{tang2026improving} or online on states visited by
the learner with an expert in the loop \citep{murray2026flowdagger, lu2026unified}.

\section{DS-GRPO: Steering in Noise Space, Verifying in Action Space}
\label{sec:method}

\begin{figure}[t]
    \centering
    \includegraphics[width=\linewidth]{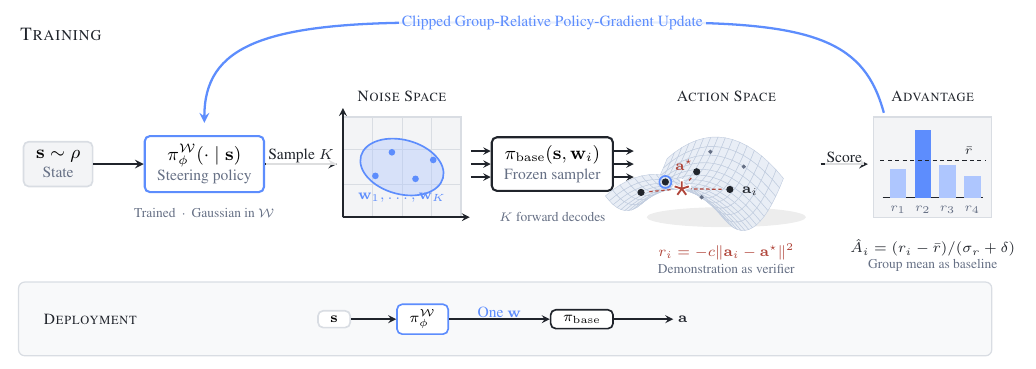}
    \caption{\small DS-GRPO optimizes against a demonstration action by drawing $K$ noise samples, decoding them through the frozen
    $\pi_{\mathrm{base}}$ and scoring them based on distance to $\mathbf{a}^\star$ in
    action space. During deployment, we sample through the steering policy $\pi^\mathcal{W}_\phi$ and
    decode with the base policy $\pi_\text{base}$. See \Cref{alg:dsgrpo}.}
    \label{fig:method}
\end{figure}

DS-GRPO keeps the \emph{form} of \cref{eq:dsrl}, where the score operates in action space, and the \emph{data} of
\cref{eq:dsbc}, enabling learning from demonstrations. In \Cref{sec:method:verifier}, we formulate the optimization objective, and in \cref{sec:method:grpo}, we show a tractable algorithm for optimizing this objective through group-relative policy
gradients. As illustrated in \cref{fig:method}, the algorithm uses only forward passes through the frozen sampler, avoiding the drawbacks of sampler inversion.

\subsection{Demonstrations as Action-Space Verifiers}
\label{sec:method:verifier}

Inversion-based methods use a demonstration as a \emph{label}: they ask which
noise would have produced $\mathbf{a}^\star$ and pull the steering policy
toward that noise. We use the same demonstration as a \emph{verifier}: it
scores action chunks that the steered policy actually produces based on their distance to the expert action, and assigns a reward to each sample. The verifier is the negative squared distance to the
demonstrated action,
\begin{equation}
    r(\mathbf{a};\, \mathbf{s}) \;=\; -c\,\big\| \mathbf{a} - \mathbf{a}^\star(\mathbf{s}) \big\|^2,
    \label{eq:verifier}
\end{equation}
taken in action space, with a fixed normalization factor $c>0$ for each backend (\cref{app:impl}). We maximize the expected verifier score over demonstration states,
\begin{equation}
    J(\phi) \;=\;
    \mathbb{E}_{\mathbf{s}\sim\rho}\;
    \mathbb{E}_{\mathbf{w}\sim\pi^{\mathcal{W}}_\phi(\cdot\mid\mathbf{s})}
    \Big[\, r\big(\pi_{\mathrm{base}}(\mathbf{s},\mathbf{w});\, \mathbf{s}\big) \Big],
    \label{eq:objective}
\end{equation}
where $\rho$ is the state distribution of the offline dataset or the online replay buffer, held fixed during each policy update.

\subsection{Group-Relative Policy Gradient Through a Frozen Sampler}
\label{sec:method:grpo}

We optimize \Cref{eq:objective} with its score-function gradient, obtained through the log-derivative trick:
\begin{equation}
    \nabla_\phi J \;=\;
    \mathbb{E}\Big[\, r\big(\pi_{\mathrm{base}}(\mathbf{s},\mathbf{w});\mathbf{s}\big)\,
    \nabla_\phi \log \pi^{\mathcal{W}}_\phi(\mathbf{w}\mid\mathbf{s}) \Big].
    \label{eq:pg}
\end{equation}
Crucially, this formulation treats the sampler as a black box, where candidates can be sampled, decoded, scored and re-weighted, and nothing is ever differentiated through
$\pi_{\mathrm{base}}$.

Following the same formulation as GRPO \citep{shao2024deepseekmath}, we enable critic-free updates through sampling from a group of candidates, and optimize the policy directly using the relative rewards within that group. More concretely, at each sampled state $\mathbf{s}$, we draw a group of $K$ noises
$\mathbf{w}_1,\dots,\mathbf{w}_K \sim \pi^{\mathcal{W}}_{\phi_{\mathrm{old}}}(\cdot\mid\mathbf{s})$, decode each one into action space as $\mathbf{a}_i = \mathrm{stopgrad}\big(\pi_{\mathrm{base}}(\mathbf{s},\mathbf{w}_i)\big)$,
score them with the reward function $r_i = r(\mathbf{a}_i;\mathbf{s})$, and standardize within the
group:
\begin{equation}
    \hat{A}_i \;=\; \frac{r_i - \bar{r}}{\sigma_r + \delta},
    \qquad
    \bar{r} = \tfrac{1}{K}\textstyle\sum_{j} r_j,\quad
    \sigma_r = \big(\tfrac{1}{K-1}\textstyle\sum_{j} (r_j - \bar{r})^2\big)^{1/2}.
    \label{eq:advantage}
\end{equation}
Because all $K$ candidates share the state and the demonstration, their
scores are directly comparable: the group average serves as a state-specific baseline
and avoids a learned value network at the cost of $K$ forward decodes. Averaging over $\mathbf{s}\sim\rho$ and groups sampled from the old policy at each state, we maximize the clipped surrogate
\begin{equation}
    \mathcal{L}(\phi) \;=\;
    \mathbb{E}_{\mathbf{s}\sim\rho}\,
    \frac{1}{K}\sum_{i=1}^{K}
    \min\!\Big(\rho_i(\phi)\,\hat{A}_i,\;
               \mathrm{clip}\big(\rho_i(\phi),\,1-\varepsilon,\,1+\varepsilon\big)\,\hat{A}_i\Big),
    \rho_i(\phi) = \frac{\pi^{\mathcal{W}}_\phi(\mathbf{w}_i\mid\mathbf{s})}
                        {\pi^{\mathcal{W}}_{\phi_{\mathrm{old}}}(\mathbf{w}_i\mid\mathbf{s})}.
    \label{eq:grpo}
\end{equation}

Following DAPO \citep{yu2026dapo}, we add no KL penalty and keep no reference policy. To avoid variance collapse, we lower-bound each component of the learned standard deviation $\boldsymbol{\sigma}_\phi$ by $\sigma_\text{min}$. With one Adam step per batch, $\rho_i = 1$ at the update and the clip is inactive, so the update is REINFORCE with the group-normalized advantage, as in the original GRPO \citep{shao2024deepseekmath}; \cref{app:update-rule} ablates the group baseline, the clip and the number of steps per batch.

\begin{figure}[t]
    \centering
    \includegraphics[width=\linewidth]{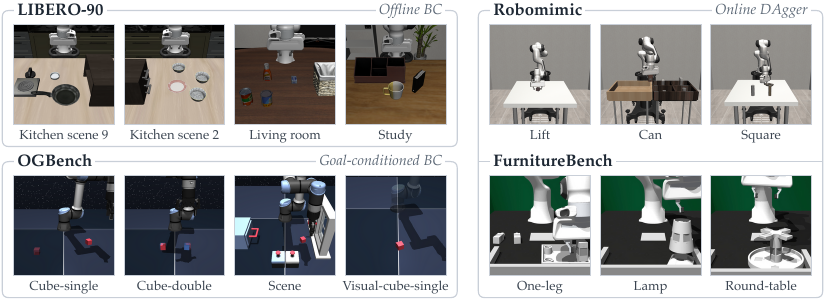}
    \caption{\small \textbf{Representative Simulation Environments.} We use LIBERO-90 for Offline BC, OGBench for Goal-conditioned BC, and Robomimic as well as FurnitureBench for Online DAgger experiments.}
    \label{fig:envs}
\end{figure}

\setcounter{topnumber}{1}
\setlength{\intextsep}{6pt}

\section{Experiments}
\label{sec:exp}

In this section, we aim to answer the following three questions through our experiments:\begin{itemize}
    \item[\textbf{(Q1)}] How does DS-GRPO perform compared to noise-space regression for offline adaptation?
    \item[\textbf{(Q2)}] Does this method transfer to better performance or efficiency for online adaptation?
    \item[\textbf{(Q3)}] Is DS-GRPO a practical and effective approach for real-world tasks?
\end{itemize}

\subsection{Experimental Setup}
\label{sec:exp:setup}

\paragraph{Simulation Environments and Task Setups.}
We showcase representative simulation environments used for evaluation in \Cref{fig:envs}. For Offline BC, we adapt a pretrained policy with per-task successful trajectories in \texttt{LIBERO-90} \citep{liu2023libero}. Following \citet{tang2026improving}, we use generalist control policies fine-tuned on the remaining sets of LIBERO to serve as base policies, including the VLA models $\pi_{0.5}$~\citep{pi05} and StarVLA~\citep{community2026starvla}, and the World-Action Model Fast-WAM~\citep{yuan2026fast}. For Goal-conditioned BC, we select four manipulation tasks in \texttt{OGBench} \citep{ogbench_park2025}: \texttt{cube-single}, \texttt{cube-double}, \texttt{scene} and pixel-based
\texttt{visual-cube-single}. The base policy is a chunked flow prior trained on data without goals, and the aim is to learn a goal-conditioned steering policy that adapts the goal-agnostic base. For Online DAgger, we use 3 tasks in \emph{Robomimic} \citep{robomimic2021} (\texttt{lift}, \texttt{can}, \texttt{square}) and 3 tasks in \emph{FurnitureBench} \citep{heo2023furniturebench} (\texttt{one\_leg},
\texttt{lamp}, \texttt{round\_table}). The base policies and expert policies are taken from DPPO \citep{ren2025diffusion}, where the base policy is trained via offline supervised learning, and the expert policy is fine-tuned from the base policy via DPPO.

\paragraph{Real-World Experimental Setup.} For real-world experiments, we focus on improving a policy's performance via human-intervention or demonstration data. We attach a pair of dexterous Wuji hands onto a bimanual arm as our hardware setup, and experiment on four tasks: \texttt{Pick-and-Place} and \texttt{Peg-Insertion} with first-generation hands, and \texttt{Place-Plate} and \texttt{Screw-Lightbulb} with second-generation hands, as shown in \cref{fig:real}. The base policy is acquired by supervised fine-tuning of $\pi_{0.5}$ on the task's teleoperated demonstrations, and we collect human intervention data by rolling out the base policy and letting human experts take over when early signs of failure appear, or, for the two new tasks, $50$ new demonstrations. We then learn through diffusion steering via offline supervised learning on these data and test the success rate of the adapted policy following the same protocol as base policy evaluation.

\paragraph{Baselines.} For offline BC, goal-conditioned BC and real-world tasks, we compare against the noise-space regression method: DSBC \citep{tang2026improving}, which inverts demonstrations into noise labels by approximating the reversal with the end-point velocity and regresses a Gaussian noise policy onto them. In the online DAgger settings the baseline is FlowDAgger \citep{murray2026flowdagger}, which inverts expert corrections via per-step fixed-point iteration and regresses a deterministic noise policy by MSE; there we also include DSRL \citep{wagenmaker2025steering}, an RL method that learns a steering policy from environment rewards rather than teacher labels. It therefore does not receive the teacher labels that FlowDAgger and DS-GRPO use, so this comparison is not information-matched.

\begin{table}[t]
\centering
\begin{minipage}[t]{0.485\linewidth}\vspace{0pt}
\captionsetup{skip=5pt}

\begin{minipage}[t][39pt][t]{\linewidth}
\captionof{table}{\small \textbf{Average Success Rate (\%) on LIBERO-90.} We use 50 trials per task on 89 tasks. Adapted policies show mean $\pm$ s.d.\ over two training seeds.}
\label{tab:libero}

\end{minipage}
\centering
\footnotesize
\setlength{\tabcolsep}{3pt}
\begin{tabular*}{\linewidth}{@{\extracolsep{\fill}}lccc@{}}
\toprule
Base policy & Base & DSBC & DS-GRPO \\
\midrule
$\pi_{0.5}$ & 28.2 & 43.5{\scriptsize$\pm$0.1} & \textbf{53.4}{\scriptsize$\pm$0.3} \\
StarVLA & 18.8 & 18.1{\scriptsize$\pm$0.3} & \textbf{52.9}{\scriptsize$\pm$0.6} \\
Fast-WAM & 13.0 & 13.7{\scriptsize$\pm$0.0} & \textbf{17.7}{\scriptsize$\pm$0.4} \\
\midrule
Average & 20.0 & 25.1 & \textbf{41.3} \\
\bottomrule
\end{tabular*}

\end{minipage}\hfill
\begin{minipage}[t]{0.485\linewidth}\vspace{0pt}
\captionsetup{skip=5pt}

\begin{minipage}[t][39pt][t]{\linewidth}
\captionof{table}{\small \textbf{Success Rate (\%) on OGBench.} Adapted policies show mean $\pm$ s.d.\ over three seeds. We evaluate the goal-agnostic prior (GA-BC) once.}
\label{tab:ogbench}
\end{minipage}\par
\centering
\footnotesize

\setlength{\tabcolsep}{3pt}
\begin{tabular*}{\linewidth}{@{\extracolsep{\fill}}lccc@{}}
\toprule
Environment & GA-BC & DSBC & DS-GRPO \\
\midrule
Cube-single & 10.4 & 84.1{\scriptsize$\pm$3.7} & \textbf{93.4}{\scriptsize$\pm$1.9} \\
Cube-double & 1.6 & 8.8{\scriptsize$\pm$1.2} & \textbf{28.2}{\scriptsize$\pm$2.4} \\
Scene & 2.4 & 38.8{\scriptsize$\pm$2.4} & \textbf{42.6}{\scriptsize$\pm$2.0} \\
Visual-cube-single & 4.0 & 74.0{\scriptsize$\pm$3.0} & \textbf{91.4}{\scriptsize$\pm$1.1} \\
\midrule
Average & 4.6 & 51.4 & \textbf{63.9} \\
\bottomrule
\end{tabular*}

\end{minipage}
\end{table}

\Needspace{5\baselineskip}
\subsection{Offline Adaptation: Single-Task Behavior Cloning}
\label{sec:exp:bc}

To evaluate DS-GRPO's effectiveness in single-task offline adaptation, we utilize LIBERO-90 \citep{liu2023libero} as our testbed. Following the evaluation protocol of \citet{tang2026improving}, we use generalist embodied policies trained on the remaining LIBERO suites and adapt each policy separately to each LIBERO-90 task using the task's successful demonstrations. For our evaluation, we use two representative VLA baselines: $\pi_{0.5}$ and StarVLA, as well as one representative WAM baseline: Fast-WAM. These baselines are acquired by training on the remaining datasets for LIBERO, either via supervised fine-tuning or via training from scratch. Both steering networks are trained from scratch with two random training seeds; DSBC follows the exact recipe of \citet{tang2026improving} ($12{,}500$ updates of batch $128$), and DS-GRPO runs $2{,}000$ training iterations of $16$ states with $K=8$ candidates each. Since one task contains no successful episode, we evaluate on the remaining 89 tasks. As shown in \cref{tab:libero}, DS-GRPO improves every base policy and consistently outperforms DSBC on all evaluated base policies, demonstrating its effectiveness for offline single-task adaptation.

\Needspace{5\baselineskip}
\subsection{Offline Adaptation: Multi-Task Goal-Conditioned Steering}
\label{sec:exp:gc}

Furthermore, we investigate whether we can learn a general steering policy applicable to multiple tasks. Here, we focus on offline learning with an external goal condition, using manipulation tasks in \texttt{OGBench} \citep{ogbench_park2025}, in which different goals share the same environment, but success is measured based on whether the corresponding goal is satisfied. The base prior is trained on the task's play data without ever seeing a goal; one goal-conditioned steering network per environment then reweights this frozen distribution conditioned on the goal variable via offline behavior cloning on all demonstrations in this environment. Importantly, in order to perform well in this evaluation setup, the algorithm must learn a general mapping that can be effective across multiple tasks based on the conditioned goal. Both DSBC and DS-GRPO use $100$k updates of $512$ states. DS-GRPO decodes $K=32$ candidates per state, so the two methods use different numbers of generator calls (\cref{app:compute}). For each adapted policy, we average success over 50 episodes per goal, the last three checkpoints and three seeds. As shown in \cref{tab:ogbench}, by steering a goal-agnostic base policy, DS-GRPO substantially improves the prior's near-zero success rate while outperforming DSBC in every evaluated environment. 

\begin{figure}[t]
    \centering
    \includegraphics[width=\linewidth]{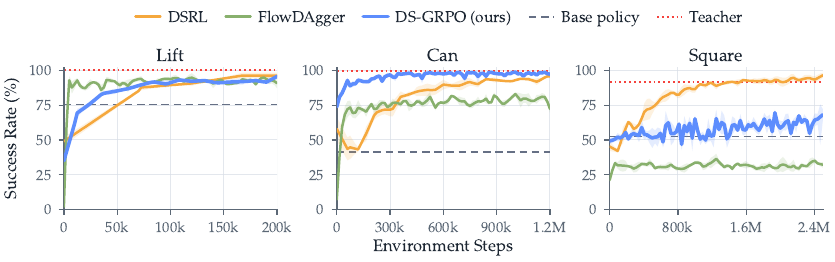}
    \caption{\small \textbf{Success Rate versus Environment Steps on Robomimic.} Mean over three seeds (shaded: $\pm 1$ s.d.).}
    \label{fig:robomimic}
    \par\vspace{8pt}
    \includegraphics[width=\linewidth]{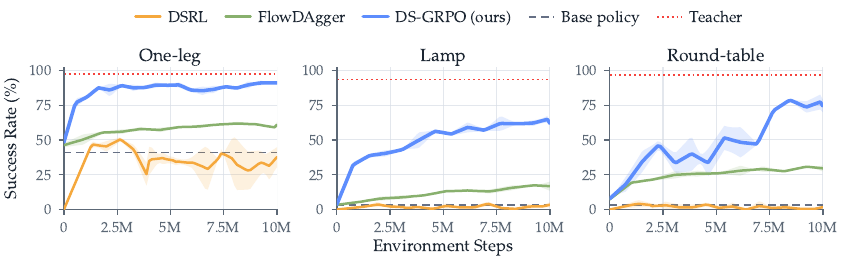}
    \caption{\small \textbf{Success Rate versus Environment Steps on FurnitureBench.} Same arms and protocol as \cref{fig:robomimic}.}
    \label{fig:furniture}
\end{figure}

\Needspace{6\baselineskip}
\subsection{Online Adaptation: Continual Improvement Through DAgger}
\label{sec:exp:dagger}

To evaluate whether DS-GRPO's superior performance in offline adaptation transfers to the online setting, we evaluate using two benchmarks: \texttt{Robomimic} \citep{robomimic2021} (\texttt{lift},
\texttt{can}, \texttt{square}), a widely adopted robot manipulation benchmark, and \texttt{FurnitureBench} \citep{heo2023furniturebench} (\texttt{one\_leg},
\texttt{lamp}, \texttt{round\_table}), a highly challenging benchmark for long-horizon high-precision assembly tasks. For the two DAgger methods, an expert provides action labels at states visited by each learner.
We update each steering network using
the aggregated state--action buffer, while keeping the base policy frozen. For each task, the base policy is the frozen diffusion policy released with DPPO \citep{ren2025diffusion}, and the teacher is the same checkpoint fine-tuned with DPPO's recipe. Every arm runs to the same environment-step budget per task ($200$K / $1.2$M / $2.5$M on Robomimic, $10$M on FurnitureBench) over three training seeds, and we report the final evaluation at the budget end ($200$ episodes on Robomimic, $512$ on FurnitureBench), as well as learning curves. Because the samplers in DPPO clamp their predictions to $\pm 1$ at each denoising step, the map from noise to action is many-to-one, and an expert action may have no exact preimage. We therefore seed FlowDAgger's fixed-point solve at the actor's prediction, refine it with $20$ Adam steps (\cref{app:baselines}), and filter inversion labels, discarding those whose decoded-action MSE against the expert chunk exceeds $10^{-3}$. The kept fractions, and the sensitivity of FlowDAgger to the threshold and to the inversion procedure, are reported in \cref{app:fd-retention}. DS-GRPO and DSRL only decode and thus need no such adjustment.

\Needspace{17\baselineskip}
\begin{wraptable}{r}{0.49\linewidth}
\vspace{-7pt}
\captionsetup{skip=3pt}

\caption{\small \textbf{Success Rate (\%) on Online DAgger.} Mean $\pm$ s.d.\ over three seeds at each task's shared budget. Bold: within one s.d.\ of the best entry in each row.}
\label{tab:dagger}

\centering
\footnotesize
\renewcommand{\arraystretch}{0.90}
\setlength{\tabcolsep}{3pt}
\begin{tabular*}{\linewidth}{@{\extracolsep{\fill}}lccc@{}}
\toprule
Task & DSRL & FlowDAgger & DS-GRPO \\
\midrule
\multicolumn{4}{@{}c}{\emph{Robomimic}}\\
\midrule
\texttt{lift} & \textbf{96.3}{\scriptsize$\pm$2.1} & 90.8{\scriptsize$\pm$3.7} & \textbf{95.7}{\scriptsize$\pm$1.5} \\
\texttt{can} & 95.7{\scriptsize$\pm$0.6} & 72.3{\scriptsize$\pm$2.9} & \textbf{97.3}{\scriptsize$\pm$0.8} \\
\texttt{square} & \textbf{96.5}{\scriptsize$\pm$1.8} & 32.2{\scriptsize$\pm$2.1} & 68.2{\scriptsize$\pm$4.0} \\
\midrule
\multicolumn{4}{@{}c}{\emph{FurnitureBench}}\\
\midrule
\texttt{one\_leg} & 37.7{\scriptsize$\pm$7.2} & 61.0{\scriptsize$\pm$2.0} & \textbf{91.0}{\scriptsize$\pm$1.2} \\
\texttt{lamp} & 3.5{\scriptsize$\pm$1.8} & 16.8{\scriptsize$\pm$3.3} & \textbf{61.9}{\scriptsize$\pm$1.0} \\
\texttt{round\_table} & 1.7{\scriptsize$\pm$0.6} & 29.6{\scriptsize$\pm$2.2} & \textbf{74.4}{\scriptsize$\pm$4.4} \\
\bottomrule
\end{tabular*}

\end{wraptable}

We report the success rates at the end of training in \Cref{tab:dagger}, and the learning curves in \cref{fig:robomimic,fig:furniture}. On \texttt{Robomimic}, DS-GRPO outperforms FlowDAgger on all three tasks, while being superior to or on par with DSRL on all tasks except \texttt{square}. On \texttt{FurnitureBench}, a long-horizon sparse-reward benchmark, DSRL clearly underperforms DAgger-based methods. Among DAgger-based methods, DS-GRPO outperforms FlowDAgger by a large margin on every FurnitureBench task, demonstrating effective online adaptation.

\WFclear
\Needspace{9\baselineskip}
\subsection{Real-World Adaptation}
\label{sec:exp:real}

We then examine whether DS-GRPO is a practical and effective approach for real-world robot adaptation. Following the real-world setup in \cref{sec:exp:setup}, we obtain the base policy by fully fine-tuning $\pi_{0.5}$ \citep{pi05} using $200$ episodes for \texttt{Pick-and-Place} and $100$ episodes for \texttt{Peg-Insertion}. We then adapt each base policy offline using $40$ human-intervention episodes per task via diffusion steering. For the \texttt{Pick-and-Place} task, we evaluate performance across different object and basket placement configurations, randomized across 5 object positions and 3 basket positions, with each combination evaluated twice, yielding a total of $30$ evaluation episodes per method. For the \texttt{Peg-Insertion} task, we evaluate precise insertion from a fixed configuration, averaging the success rate over $10$ independent evaluation episodes per method with the same reset position. Further training and evaluation details are provided in \cref{app:real}. With second-generation Wuji hands, we add \texttt{Place-Plate}, which picks up a plate and places it at its target location, and \texttt{Screw-Lightbulb}, which screws a light bulb into its socket, with the goal of making it shine. Their base policies are fine-tuned on $200$ demonstrations and adapted offline from $50$ new demonstrations, with $30$ trials per method for evaluation (\cref{app:real-new}).

\Needspace{13\baselineskip}
\begin{wraptable}{r}{0.49\linewidth}
\vspace{-2pt}
\captionsetup{skip=5pt}

    \centering
    \caption{\small \textbf{Real-world Task Success.} Success rate (\%): $30$ \texttt{Pick-and-Place} and $10$ fixed-placement \texttt{Peg-Insertion} trials per method; $30$ trials per method on the two further tasks (\cref{app:real-new}).}
    \label{tab:real}
    \footnotesize
    \setlength{\tabcolsep}{3pt}
    \begin{tabular*}{\linewidth}{@{\extracolsep{\fill}}lccc@{}}
        \toprule
        Task & Base & DSBC & DS-GRPO \\
        \midrule
        \texttt{Pick-and-Place} & $36.7$ & $43.3$ & $\mathbf{53.3}$ \\
        \texttt{Peg-Insertion} & $20.0$ & $70.0$ & $\mathbf{80.0}$ \\
        \texttt{Place-Plate} & $20.0$ & $30.0$ & $\mathbf{56.7}$ \\
        \texttt{Screw-Lightbulb} & $10.0$ & $13.3$ & $\mathbf{30.0}$ \\
        \bottomrule
    \end{tabular*}

\end{wraptable}

\begin{figure}[t]
    \centering
    \includegraphics[width=\linewidth]{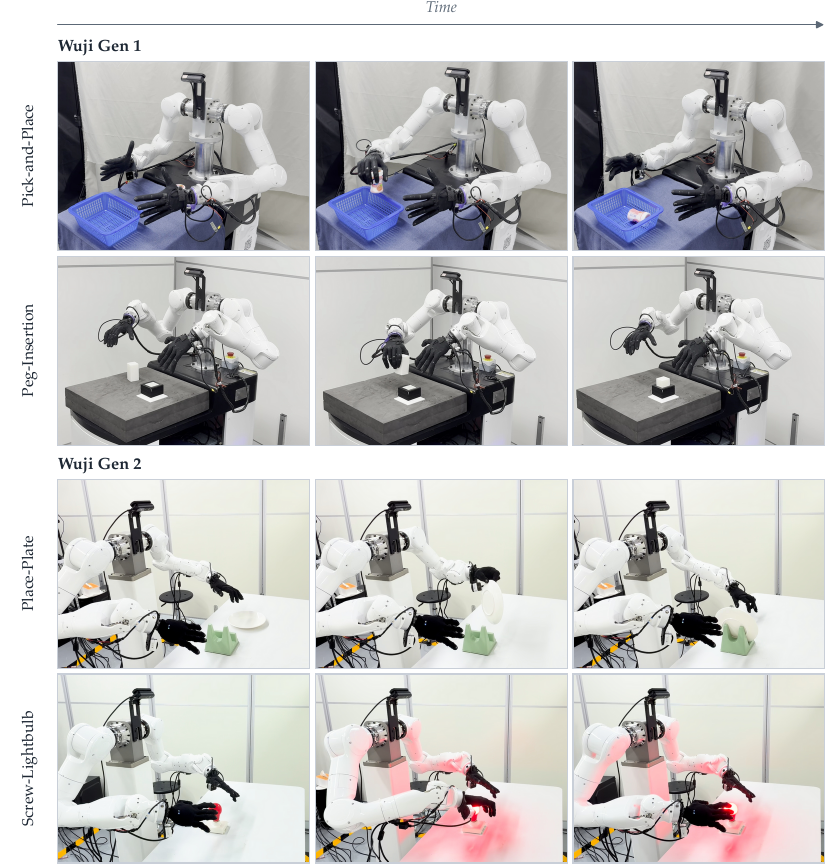}
    \caption{\small \textbf{Real-world Policy Rollouts.} Top two rows: DS-GRPO on \texttt{Pick-and-Place} and \texttt{Peg-Insertion} with first-generation Wuji hands. Bottom two rows: successful rollouts on \texttt{Place-Plate} and \texttt{Screw-Lightbulb} with second-generation Wuji hands. Each row shows three frames of one rollout in chronological order.}
    \label{fig:real}
\end{figure}

As shown in \cref{tab:real}, DS-GRPO achieves the highest observed success
rate on both first-generation tasks. It increases the base policy's \texttt{Pick-and-Place} success rate by a factor of approximately \textbf{$1.5\times$}, while boosting the success rate on \texttt{Peg-Insertion} by a factor of \textbf{$4\times$}. Furthermore, it
exceeds DSBC by $10$ percentage points on both tasks, a difference that is not statistically significant with $30$ and $10$ trials (\cref{app:real-new}). On the two second-generation tasks, DS-GRPO again reaches the highest success, $56.7\%$ and $30.0\%$ against $30.0\%$ and $13.3\%$ for DSBC; per task these differences are not significant at the $5\%$ level, but pooled over the two tasks, in a test we did not fix before the evaluation, they are significant ($p = 0.016$; \cref{app:real-new}). Taken together, these results support the effectiveness of DS-GRPO for adapting real-world policies from a small set of human corrections or demonstrations. \Cref{fig:real} shows rollouts on all four tasks. \Cref{app:real-rollouts} shows additional rollouts for the first-generation hands.

\begin{figure}[t]
    \centering
    \includegraphics[width=\linewidth]{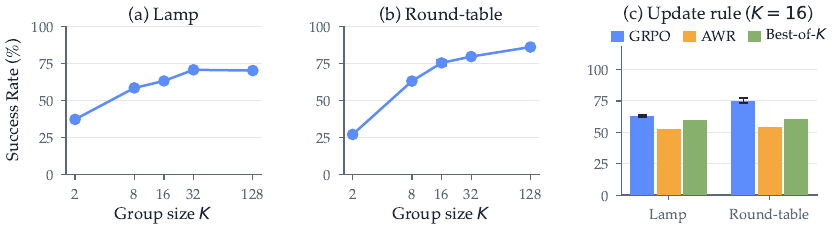}
    \caption{\small \textbf{Ablations of DS-GRPO on FurnitureBench.} \emph{(a, b)} Effect of group size $K \in \{2,8,16,32,128\}$ on success rate. \emph{(c)} Comparison of optimization objectives at $K=16$: DS-GRPO uses signed group-relative advantages, whereas AWR and best-of-$K$ use non-negative weights. All three methods use the same number of sampled candidates per state, isolating the effect of different optimization objectives.}
    \label{fig:ablations}
\end{figure}

\subsection{Analysis and Ablations}
\label{sec:exp:ablations}

\paragraph{Group size $K$.} To understand the impact of group size, we ablate the group size $K$ on two tasks in FurnitureBench: \texttt{lamp} and \texttt{round\_table}. Specifically, we sweep $K \in \{2, 8, 32, 128\}$ while keeping the other hyperparameters the same, and compare against the reported results in \cref{fig:furniture}, obtained at $K=16$. As shown in \cref{fig:ablations}, with larger group sizes, the success rate of the resulting policies generally improves, although at the cost of more forward passes. This is well within expectations, since more samples can result in better within-group baseline estimation and better exploration. Full transition versus success rate curves are provided in \cref{app:ablation-curves}.

\paragraph{Optimization Objective: versus Best-of-$K$ and AWR.} We next ablate whether the gains of DS-GRPO come solely from larger sample counts, rather than the group-relative policy gradient optimization objective. Here we compare against two alternative objectives: \textit{best-of-$K$}, which assigns all weight to the highest-scoring candidate sampled, and \textit{advantage-weighted regression (AWR)} \citep{peng2019advantage}, which assigns non-negative
weights proportional to exponentiated advantages. Importantly, DS-GRPO uses signed advantages to reinforce above-average candidates and \textit{explicitly penalize below-average ones}, whereas the two alternatives use only non-negative weights. As shown in \cref{fig:ablations}, DS-GRPO matches or outperforms both alternatives on both tasks under matched sample counts, supporting the effectiveness of the objective. Further details are provided in \cref{app:ablation-curves}.

\paragraph{Estimator and Temperature.} Backpropagating the distance through the frozen sampler (DS-BPTT; \cref{app:bptt}) stays below DS-GRPO on state-based OGBench and Robomimic and performs comparably on a 10-task LIBERO subset using $2.2\times$ as much peak memory; a lower noise scale alone does not explain the gains (\cref{app:temperature}).

\section{Related Work}

\paragraph{Adaptation of Generative Control Policies.} Given a pretrained generative policy, adapting the policy to new tasks or domains involves two design axes: problem setting and modulation space. Regarding problem setting, there exist three prevailing setups. \textit{Offline Behavior Cloning} adapts from a fixed
set of expert demonstrations \citep{torabi2018behavioral} offline; \textit{Online DAgger} \citep{ross2011reduction} queries an expert online at the states the learner actually visits; \textit{Online RL} is also learning online, but admits only a reward function and no expert policy \citep{ren2025diffusion,xu2026rl}. 

On the second axis, adaptation of a generative control policy largely falls into three categories: full fine-tuning, residual or noise-space steering. Full fine-tuning is the most expressive as well as most compute-heavy option, though backpropagation through the diffusion chain makes reinforcement learning relatively challenging \citep{ ren2025diffusion, patil2026ogpo}. Residual policies learn a residual correction of the base policy's output while keeping the base policy frozen \citep{ ankile2025residual, ankile2025imitation, dong2026expo,  xu2026compliant,sun2026prior}, being relatively compute-efficient but unconstrained by the base policy's support and blind to its
multimodal structure. Noise-space steering acts on the input noise of the
base policy \citep{wagenmaker2025steering,su2026rfs}, reweighting the base policy distribution and thus remaining support-constrained
\citep{yu2026support}.

\paragraph{Policy Optimization with Verifiable Reward.}
RLVR \citep{lambert2024tulu} optimizes a policy against a computed, verifiable reward, usually instantiated as updating the policy based on critic-free group-relative policy gradients \citep{shao2024deepseekmath,guo2025deepseek}.
The objective and its popular instantiation, GRPO, have since moved from language models to diffusion and flow generators \citep{xue2025dancegrpo,liu2026flow} and to the post-training of VLA models \citep{li2026simplevla,sharma2026world}. These methods adapt the generative model itself. In contrast, DS-GRPO updates only a lightweight noise-space steering policy, using demonstration agreement in action space as the reward, without
backpropagating through the frozen generator.

\section{Conclusion}
\label{sec:conclusion}

We present DS-GRPO, a diffusion-steering method that combines
learning from demonstrations with direct verification in action space. By treating demonstrations as action-space verifiers, DS-GRPO evaluates actions decoded from sampled noises and updates a lightweight steering policy through group-relative policy gradients. This directly ties steering policy updates to demonstration agreement in action space, avoiding noise-space regression without requiring a critic, sampler inversion, or backpropagation through the frozen generator. Experiments across offline behavior cloning, goal-conditioned behavior cloning, and online DAgger demonstrate the effectiveness of our approach. Moreover, DS-GRPO reaches the highest observed success rate on four real-world dexterous manipulation
tasks. Taken together, these results show that action-space verification can provide an effective learning signal for adapting frozen generative policies from demonstrations, providing a concrete step towards efficient yet effective robot policy adaptation.

\paragraph{Limitations.}
There are several limitations of DS-GRPO. First, like all other diffusion-steering methods, DS-GRPO can only re-weight behaviors the frozen policy already exhibits, which bounds performance due to the limited support of the base policy. Second, its training cost grows linearly with the group size $K$ through forward decodes of the base policy: offline it needs more generator calls than DSBC, whose labels could be inverted once offline and cached for future use, while in online DAgger it needs fewer than FlowDAgger as we implement it, with a refined inversion for the clamped sampler; in exchange, it needs only forward access to the base policy and inference-level memory (\cref{app:compute}). Third, DS-GRPO requires demonstrations; we leave combining it with reinforcement learning, as \citet{tang2026improving} do for DSBC, to future work. Lastly, it scores decoded actions by their distance to a single demonstrated action, a proxy for task success (\cref{app:mse-sr}); like regression-based behavior cloning, it can favor actions near the mean of nearby demonstrations and penalize equally valid alternatives. The distance can be replaced by another action-space verifier or combined with a task reward.

\clearpage
\subsection*{AI use statement}
We use large language models to assist with code development and writing refinement, including improving sentence clarity, correcting typos, and checking for grammatical mistakes. We did not use generative AI tools to develop the research ideas or
methodology, to design or interpret the experiments, or to outline the paper. We have reviewed all AI-assisted work. We take responsibility for the final content of this work, including text or
artifacts produced with the aid of generative AI.

\subsection*{Ethics statement}
This study does not involve human subjects. All simulation datasets, base models, and benchmarks are obtained through publicly available channels and were used in compliance with their licenses and terms. Real-robot experiments were carried out in a controlled laboratory environment under human supervision, following standard safety protocols. The authors declare no conflicts of interest.

\subsection*{Reproducibility statement}
We have taken concrete steps to ensure that our results are reproducible. We have included detailed descriptions of our method in \cref{app:impl}. Training hyperparameters and implementation details are provided in \cref{app:hparams,app:baselines}.
We also provide detailed descriptions of how our real-world experiments are conducted in \cref{app:real,app:real-new}. We will release the full source code and trained model checkpoints upon publication to ensure full reproducibility and facilitate future extensions.

\setlength{\bibsep}{4.2pt plus 0.3pt minus 0.3pt}
\bibliographystyle{iclr2027_conference}
\bibliography{refs}

\begin{thebibliography}{44}
\providecommand{\natexlab}[1]{#1}
\providecommand{\url}[1]{\texttt{#1}}
\expandafter\ifx\csname urlstyle\endcsname\relax
  \providecommand{\doi}[1]{doi: #1}\else
  \providecommand{\doi}{doi: \begingroup \urlstyle{rm}\Url}\fi

\bibitem[Ankile et~al.(2025{\natexlab{a}})Ankile, Jiang, Duan, Shi, Abbeel, and
  Nagabandi]{ankile2025residual}
Lars Ankile, Zhenyu Jiang, Rocky Duan, Guanya Shi, Pieter Abbeel, and Anusha
  Nagabandi.
\newblock {Residual off-policy RL for finetuning behavior cloning policies}.
\newblock \emph{arXiv preprint arXiv:2509.19301}, 2025{\natexlab{a}}.

\bibitem[Ankile et~al.(2025{\natexlab{b}})Ankile, Simeonov, Shenfeld,
  Torne~Villasevil, and Agrawal]{ankile2025imitation}
Lars Ankile, Anthony Simeonov, Idan Shenfeld, Marcel Torne~Villasevil, and
  Pulkit Agrawal.
\newblock {From imitation to refinement: Residual RL for precise assembly}.
\newblock In \emph{2025 IEEE International Conference on Robotics and
  Automation (ICRA)}, pp.\  3164--3171. IEEE, 2025{\natexlab{b}}.

\bibitem[Barreiros et~al.(2026)Barreiros, Beaulieu, Bhat,
  et~al.]{barreiros2026careful}
Jose Barreiros, Andrew Beaulieu, Aditya Bhat, et~al.
\newblock {A careful examination of large behavior models for multitask
  dexterous manipulation}.
\newblock \emph{Science Robotics}, 11\penalty0 (113):\penalty0 eaea6201, 2026.

\bibitem[Black et~al.(2024)Black, Brown, Driess, Esmail, Equi, Finn, Fusai,
  Groom, Hausman, Ichter, et~al.]{black2024pi_0}
Kevin Black, Noah Brown, Danny Driess, Adnan Esmail, Michael Equi, Chelsea
  Finn, Niccolo Fusai, Lachy Groom, Karol Hausman, Brian Ichter, et~al.
\newblock {$\pi_0$: A Vision-Language-Action Flow Model for General Robot
  Control}.
\newblock \emph{arXiv preprint arXiv:2410.24164}, 2024.

\bibitem[Chen \& Jiang(2019)Chen and Jiang]{chen2019information}
Jinglin Chen and Nan Jiang.
\newblock {Information-theoretic considerations in batch reinforcement
  learning}.
\newblock In \emph{International Conference on Machine Learning}, pp.\
  1042--1051. PMLR, 2019.

\bibitem[Chi et~al.(2025)Chi, Xu, Feng, Cousineau, Du, Burchfiel, Tedrake, and
  Song]{chi2025diffusion}
Cheng Chi, Zhenjia Xu, Siyuan Feng, Eric Cousineau, Yilun Du, Benjamin
  Burchfiel, Russ Tedrake, and Shuran Song.
\newblock {Diffusion policy: Visuomotor policy learning via action diffusion}.
\newblock \emph{The International Journal of Robotics Research}, 44\penalty0
  (10-11):\penalty0 1684--1704, 2025.

\bibitem[{DeepSeek-AI} et~al.(2025){DeepSeek-AI}, Guo, Yang, Zhang, Song, Wang,
  Zhu, Xu, Zhang, Ma, Bi, et~al.]{guo2025deepseek}
{DeepSeek-AI}, Daya Guo, Dejian Yang, Haowei Zhang, Junxiao Song, Peiyi Wang,
  Qihao Zhu, Runxin Xu, Ruoyu Zhang, Shirong Ma, Xiao Bi, et~al.
\newblock {DeepSeek-R1: Incentivizing reasoning capability in LLMs via
  reinforcement learning}.
\newblock \emph{arXiv preprint arXiv:2501.12948}, 2025.

\bibitem[Dong et~al.(2026)Dong, Li, Sadigh, and Finn]{dong2026expo}
Perry Dong, Qiyang Li, Dorsa Sadigh, and Chelsea Finn.
\newblock {EXPO: Stable reinforcement learning with expressive policies}.
\newblock In \emph{International Conference on Learning Representations},
  volume 2026, pp.\  131379--131394, 2026.

\bibitem[Du et~al.(2019)Du, Kakade, Wang, and Yang]{du2019good}
Simon~S Du, Sham~M Kakade, Ruosong Wang, and Lin~F Yang.
\newblock {Is a good representation sufficient for sample efficient
  reinforcement learning?}
\newblock \emph{arXiv preprint arXiv:1910.03016}, 2019.

\bibitem[Heo et~al.(2023)Heo, Lee, Lee, and Lim]{heo2023furniturebench}
Minho Heo, Youngwoon Lee, Doohyun Lee, and Joseph~J. Lim.
\newblock {FurnitureBench: Reproducible Real-World Benchmark for Long-Horizon
  Complex Manipulation}.
\newblock In \emph{Robotics: Science and Systems}, 2023.

\bibitem[Lambert et~al.(2024)Lambert, Morrison, Pyatkin, Huang, Ivison,
  Brahman, Miranda, Liu, Dziri, Lyu, et~al.]{lambert2024tulu}
Nathan Lambert, Jacob Morrison, Valentina Pyatkin, Shengyi Huang, Hamish
  Ivison, Faeze Brahman, Lester James~V Miranda, Alisa Liu, Nouha Dziri, Shane
  Lyu, et~al.
\newblock {Tulu 3: Pushing frontiers in open language model post-training}.
\newblock \emph{arXiv preprint arXiv:2411.15124}, 2024.

\bibitem[Li et~al.(2026)Li, Zuo, Yu, Zhang, Yang, Zhang, Zhu, Zhang, Chen, Cui,
  et~al.]{li2026simplevla}
Haozhan Li, Yuxin Zuo, Jiale Yu, Yuhao Zhang, Zhaohui Yang, Kaiyan Zhang,
  Xuekai Zhu, Yuchen Zhang, Tianxing Chen, Ganqu Cui, et~al.
\newblock {SimpleVLA-RL: Scaling VLA training via reinforcement learning}.
\newblock In \emph{International Conference on Learning Representations},
  volume 2026, pp.\  125846--125869, 2026.

\bibitem[Lipman et~al.(2022)Lipman, Chen, Ben-Hamu, Nickel, and
  Le]{lipman2022flow}
Yaron Lipman, Ricky~TQ Chen, Heli Ben-Hamu, Maximilian Nickel, and Matt Le.
\newblock {Flow matching for generative modeling}.
\newblock \emph{arXiv preprint arXiv:2210.02747}, 2022.

\bibitem[Liu et~al.(2023)Liu, Zhu, Gao, Feng, Liu, Zhu, and
  Stone]{liu2023libero}
Bo~Liu, Yifeng Zhu, Chongkai Gao, Yihao Feng, Qiang Liu, Yuke Zhu, and Peter
  Stone.
\newblock {LIBERO: Benchmarking Knowledge Transfer for Lifelong Robot
  Learning}.
\newblock \emph{arXiv preprint arXiv:2306.03310}, 2023.

\bibitem[Liu et~al.(2025)Liu, Liu, Liang, Li, Liu, Wang, Wan, Zhang, and
  Ouyang]{liu2026flow}
Jie Liu, Gongye Liu, Jiajun Liang, Yangguang Li, Jiaheng Liu, Xintao Wang,
  Pengfei Wan, Di~Zhang, and Wanli Ouyang.
\newblock {Flow-GRPO: Training flow matching models via online RL}.
\newblock \emph{Advances in Neural Information Processing Systems},
  38:\penalty0 40783--40818, 2025.

\bibitem[Liu et~al.(2022)Liu, Gong, and Liu]{liu2022flow}
Xingchao Liu, Chengyue Gong, and Qiang Liu.
\newblock {Flow straight and fast: Learning to generate and transfer data with
  rectified flow}.
\newblock \emph{arXiv preprint arXiv:2209.03003}, 2022.

\bibitem[Lu et~al.(2026)Lu, Qin, Jiang, Wang, Zhang, Liang, Yang, Xu, and
  Zhao]{lu2026unified}
Junjie Lu, Xinyao Qin, Yuhua Jiang, Kaixin Wang, Chuheng Zhang, Bin Liang, Jun
  Yang, Min Xu, and Li~Zhao.
\newblock {UniSteer: Unified noise steering for efficient human-guided VLA
  adaptation}.
\newblock \emph{arXiv preprint arXiv:2605.10821}, 2026.

\bibitem[Mandlekar et~al.(2021)Mandlekar, Xu, Wong, Nasiriany, Wang, Kulkarni,
  Fei-Fei, Savarese, Zhu, and Mart\'{i}n-Mart\'{i}n]{robomimic2021}
Ajay Mandlekar, Danfei Xu, Josiah Wong, Soroush Nasiriany, Chen Wang, Rohun
  Kulkarni, Li~Fei-Fei, Silvio Savarese, Yuke Zhu, and Roberto
  Mart\'{i}n-Mart\'{i}n.
\newblock {What Matters in Learning from Offline Human Demonstrations for Robot
  Manipulation}.
\newblock In \emph{Conference on Robot Learning (CoRL)}, 2021.

\bibitem[Murray et~al.(2026)Murray, Chen, Bagaria, Fortier, Hellebrekers,
  Mullins, Gajarla, Mees, Cakmak, and Kolobov]{murray2026flowdagger}
Michael Murray, Daphne Chen, Simran Bagaria, Dean Fortier, Tess Hellebrekers,
  Galen Mullins, Harshavardhan Gajarla, Oier Mees, Maya Cakmak, and Andrey
  Kolobov.
\newblock {FlowDAgger: Human-in-the-Loop Adaptation of Generative Robot
  Policies in Latent Space}.
\newblock \emph{arXiv preprint arXiv:2607.08877}, 2026.

\bibitem[Pan et~al.(2026)Pan, Anantharaman, Huang, Jin, Pfrommer, Yuan,
  Permenter, Qu, Boffi, Shi, et~al.]{pan2026much}
Chaoyi Pan, Giridharan Anantharaman, Nai-Chieh Huang, Claire Jin, Daniel
  Pfrommer, Chenyang Yuan, Frank Permenter, Guannan Qu, Nicholas Boffi, Guanya
  Shi, et~al.
\newblock {Much ado about noising: Dispelling the myths of generative robotic
  control}.
\newblock In \emph{International Conference on Learning Representations},
  volume 2026, pp.\  90575--90614, 2026.

\bibitem[Park et~al.(2025)Park, Frans, Eysenbach, and Levine]{ogbench_park2025}
Seohong Park, Kevin Frans, Benjamin Eysenbach, and Sergey Levine.
\newblock {OGBench: Benchmarking Offline Goal-Conditioned RL}.
\newblock In \emph{International Conference on Learning Representations},
  volume 2025, pp.\  94937--94982, 2025.

\bibitem[Patil et~al.(2026{\natexlab{a}})Patil, Biza, Weng, Schmeckpeper,
  Thomason, Zhang, Sivakumar, Walters, Gopalan, Castro, et~al.]{patil2026you}
Omkar Patil, Ondrej Biza, Thomas Weng, Karl Schmeckpeper, Wil Thomason, Xiaohan
  Zhang, Kausik Sivakumar, Robin Walters, Nakul Gopalan, Sebastian Castro,
  et~al.
\newblock {You've Got a Golden Ticket: Improving Generative Robot Policies With
  A Single Noise Vector}.
\newblock \emph{arXiv preprint arXiv:2603.15757}, 2026{\natexlab{a}}.

\bibitem[Patil et~al.(2026{\natexlab{b}})Patil, Nakamoto, Agarwal, Saxena,
  Zhang, Anantharaman, Winston, Pan, Chen, Huang, et~al.]{patil2026ogpo}
Sarvesh Patil, Mitsuhiko Nakamoto, Manan Agarwal, Shashwat Saxena, Jesse Zhang,
  Giri Anantharaman, Cleah Winston, Chaoyi Pan, Douglas Chen, Nai-Chieh Huang,
  et~al.
\newblock {OGPO: Sample Efficient Full-Finetuning of Generative Control
  Policies}.
\newblock \emph{arXiv preprint arXiv:2605.03065}, 2026{\natexlab{b}}.

\bibitem[Peng et~al.(2019)Peng, Kumar, Zhang, and Levine]{peng2019advantage}
Xue~Bin Peng, Aviral Kumar, Grace Zhang, and Sergey Levine.
\newblock {Advantage-weighted regression: Simple and scalable off-policy
  reinforcement learning}.
\newblock \emph{arXiv preprint arXiv:1910.00177}, 2019.

\bibitem[{Physical Intelligence} et~al.(2025){Physical Intelligence}, Black,
  Brown, Darpinian, Dhabalia, Driess, Esmail, Equi, Finn, et~al.]{pi05}
{Physical Intelligence}, Kevin Black, Noah Brown, James Darpinian, Karan
  Dhabalia, Danny Driess, Adnan Esmail, Michael Equi, Chelsea Finn, et~al.
\newblock {$\pi_{0.5}$: a Vision-Language-Action Model with Open-World
  Generalization}.
\newblock \emph{arXiv preprint arXiv:2504.16054}, 2025.

\bibitem[Ren et~al.(2025)Ren, Lidard, Ankile, Simeonov, Agrawal, Majumdar,
  Burchfiel, Dai, and Simchowitz]{ren2025diffusion}
Allen~Z. Ren, Justin Lidard, Lars~L. Ankile, Anthony Simeonov, Pulkit Agrawal,
  Anirudha Majumdar, Benjamin Burchfiel, Hongkai Dai, and Max Simchowitz.
\newblock {Diffusion policy policy optimization}.
\newblock In \emph{International Conference on Learning Representations},
  volume 2025, pp.\  77288--77329, 2025.

\bibitem[Ross et~al.(2011)Ross, Gordon, and Bagnell]{ross2011reduction}
St{\'e}phane Ross, Geoffrey Gordon, and Drew Bagnell.
\newblock {A reduction of imitation learning and structured prediction to
  no-regret online learning}.
\newblock In \emph{Proceedings of the fourteenth international conference on
  artificial intelligence and statistics}, pp.\  627--635. JMLR Workshop and
  Conference Proceedings, 2011.

\bibitem[Seo et~al.(2026)Seo, Veer, Tian, Ding, Sharma, Leung, Schmerling,
  Pavone, and Bajcsy]{seo2026stressdream}
Junwon Seo, Sushant Veer, Ran Tian, Wenhao Ding, Apoorva Sharma, Karen Leung,
  Edward Schmerling, Marco Pavone, and Andrea Bajcsy.
\newblock {StressDream: Steering Video World Models for Robust Policy
  Evaluation and Improvement}.
\newblock \emph{arXiv preprint arXiv:2606.00267}, 2026.

\bibitem[Shao et~al.(2024)Shao, Wang, Zhu, Xu, Song, Bi, Zhang, Zhang, Li, Wu,
  et~al.]{shao2024deepseekmath}
Zhihong Shao, Peiyi Wang, Qihao Zhu, Runxin Xu, Junxiao Song, Xiao Bi, Haowei
  Zhang, Mingchuan Zhang, YK~Li, Yang Wu, et~al.
\newblock {DeepSeekMath: Pushing the limits of mathematical reasoning in open
  language models}.
\newblock \emph{arXiv preprint arXiv:2402.03300}, 2024.

\bibitem[Sharma et~al.(2026)Sharma, Sun, Lu, Zhang, Liu, and
  Yang]{sharma2026world}
Ansh~Kumar Sharma, Yixiang Sun, Ninghao Lu, Yunzhe Zhang, Jiarao Liu, and
  Sherry Yang.
\newblock {World-Gymnast: Training robots with reinforcement learning in a
  world model}.
\newblock \emph{arXiv preprint arXiv:2602.02454}, 2026.

\bibitem[Song et~al.(2020)Song, Meng, and Ermon]{song2020denoising}
Jiaming Song, Chenlin Meng, and Stefano Ermon.
\newblock {Denoising diffusion implicit models}.
\newblock \emph{arXiv preprint arXiv:2010.02502}, 2020.

\bibitem[{StarVLA Community}(2026)]{community2026starvla}
{StarVLA Community}.
\newblock {StarVLA: A Lego-like Codebase for Vision-Language-Action Model
  Developing}.
\newblock \emph{arXiv preprint arXiv:2604.05014}, 2026.

\bibitem[Su et~al.(2026)Su, Westenbroek, Nagabandi, and Gupta]{su2026rfs}
Entong Su, Tyler Westenbroek, Anusha Nagabandi, and Abhishek Gupta.
\newblock {RFS: Reinforcement learning with residual flow steering for
  dexterous manipulation}.
\newblock In \emph{International Conference on Learning Representations},
  volume 2026, pp.\  141744--141760, 2026.

\bibitem[Sun \& Song(2026)Sun and Song]{sun2026prior}
Zhanyi Sun and Shuran Song.
\newblock {From prior to pro: Efficient skill mastery via distribution
  contractive RL finetuning}.
\newblock \emph{arXiv preprint arXiv:2603.10263}, 2026.

\bibitem[Tang et~al.(2026)Tang, Chen, Wagenmaker, Finn, and
  Levine]{tang2026improving}
Andy Tang, William Chen, Andrew Wagenmaker, Chelsea Finn, and Sergey Levine.
\newblock {Improving Robotic Generalist Policies via Flow Reversal Steering}.
\newblock \emph{arXiv preprint arXiv:2606.13675}, 2026.

\bibitem[Torabi et~al.(2018)Torabi, Warnell, and Stone]{torabi2018behavioral}
Faraz Torabi, Garrett Warnell, and Peter Stone.
\newblock {Behavioral cloning from observation}.
\newblock \emph{arXiv preprint arXiv:1805.01954}, 2018.

\bibitem[Wagenmaker et~al.(2025)Wagenmaker, Nakamoto, Zhang, Park, Yagoub,
  Nagabandi, Gupta, and Levine]{wagenmaker2025steering}
Andrew Wagenmaker, Mitsuhiko Nakamoto, Yunchu Zhang, Seohong Park, Waleed
  Yagoub, Anusha Nagabandi, Abhishek Gupta, and Sergey Levine.
\newblock {Steering your diffusion policy with latent space reinforcement
  learning}.
\newblock \emph{arXiv preprint arXiv:2506.15799}, 2025.

\bibitem[Xu et~al.(2026)Xu, Springenberg, Equi, Amin, Esmail, Levine, and
  Ke]{xu2026rl}
Charles Xu, Jost~Tobias Springenberg, Michael Equi, Ali Amin, Adnan Esmail,
  Sergey Levine, and Liyiming Ke.
\newblock {RL Token: Bootstrapping Online RL with Vision-Language-Action
  Models}.
\newblock \emph{arXiv preprint arXiv:2604.23073}, 2026.

\bibitem[Xu et~al.(2025)Xu, Hou, Liu, and Song]{xu2026compliant}
Xiaomeng Xu, Yifan Hou, Zeyi Liu, and Shuran Song.
\newblock {Compliant residual DAgger: Improving real-world contact-rich
  manipulation with human corrections}.
\newblock \emph{Advances in Neural Information Processing Systems},
  38:\penalty0 139559--139581, 2025.

\bibitem[Xue et~al.(2025)Xue, Wu, Gao, Kong, Zhu, Chen,
  et~al.]{xue2025dancegrpo}
Zeyue Xue, Jie Wu, Yu~Gao, Fangyuan Kong, Lingting Zhu, Mengzhao Chen, et~al.
\newblock {DanceGRPO: Unleashing GRPO on Visual Generation}.
\newblock \emph{arXiv preprint arXiv:2505.07818}, 2025.

\bibitem[Ye et~al.(2026)Ye, Ge, Zheng, Gao, Yu, Kurian, Indupuru, Tan, Zhu,
  Xiang, et~al.]{ye2026world}
Seonghyeon Ye, Yunhao Ge, Kaiyuan Zheng, Shenyuan Gao, Sihyun Yu, George
  Kurian, Suneel Indupuru, You~Liang Tan, Chuning Zhu, Jiannan Xiang, et~al.
\newblock {World action models are zero-shot policies}.
\newblock \emph{arXiv preprint arXiv:2602.15922}, 2026.

\bibitem[Yu et~al.(2025)Yu, Zhang, Zhu, Yuan, Zuo, Yue, Dai, Fan, Liu, Liu,
  Liu, et~al.]{yu2026dapo}
Qiying Yu, Zheng Zhang, Ruofei Zhu, Yufeng Yuan, Xiaochen Zuo, Yu~Yue, Weinan
  Dai, Tiantian Fan, Gaohong Liu, Juncai Liu, Lingjun Liu, et~al.
\newblock {DAPO: An open-source LLM reinforcement learning system at scale}.
\newblock \emph{Advances in Neural Information Processing Systems},
  38:\penalty0 113222--113244, 2025.

\bibitem[Yu et~al.(2026)Yu, Huey, Mukadam, Nagabandi, and Gupta]{yu2026support}
Raymond Yu, William Huey, Mustafa Mukadam, Anusha Nagabandi, and Abhishek
  Gupta.
\newblock {Support-Constrained RL Enables Real-World Policy Improvement without
  Real-World Experience}.
\newblock \emph{arXiv preprint arXiv:2606.27475}, 2026.

\bibitem[Yuan et~al.(2026)Yuan, Dong, Liu, and Zhao]{yuan2026fast}
Tianyuan Yuan, Zibin Dong, Yicheng Liu, and Hang Zhao.
\newblock {Fast-WAM: Do world action models need test-time future imagination?}
\newblock \emph{arXiv preprint arXiv:2603.16666}, 2026.

\end{thebibliography}
\appendix
\clearpage
\raggedbottom
\makeatletter
\setlength\@fptop{0pt}
\setlength\@fpsep{12pt plus 2pt}
\setlength\@fpbot{0pt plus 1fil}
\makeatother
\renewcommand{\floatpagefraction}{0.8}
\renewcommand{\bottomfraction}{0.6}
\setcounter{totalnumber}{5}
\clearpage
\section{Experimental and Implementation Details}
\label{app:details}

\subsection{DS-GRPO Implementation}
\label{app:impl}

In this subsection, we present the pseudocode and implementation details of DS-GRPO for simulation tasks. In \Cref{alg:dsgrpo}, we summarize the algorithm procedure. 

\begin{algorithm}[h]
\caption{DS-GRPO}
\label{alg:dsgrpo}
\begin{algorithmic}
\footnotesize

\BeginBox[fill=oursaccent!8]
\Function{$\pi_{\mathrm{base}}(\mathbf{s}, \mathbf{w})$}{} \Comment{\color{oursaccent} frozen sampler, forward only}
\State \Return \Call{FrozenDecode}{$\mathbf{s},\mathbf{w}$} \Comment{backend's released sampler}
\EndFunction
\EndBox

\vspace{4pt}

\State initialize steering policy $\pi^{\mathcal{W}}_{\color{oursaccent}\phi}$ with $\mu_\phi \approx 0$, $\boldsymbol{\sigma}_\phi = \sigma_0\mathbf{1}$
\While{not converged}
\State $\phi_{\mathrm{old}} \gets \phi$; \; sample states $\mathbf{s} \sim \rho$

\BeginBox[fill=white]
\LComment{\color{oursaccent} Propose and decode $K$ candidates per state}
\State $\mathbf{w}_1, \dots, \mathbf{w}_K \sim \pi^{\mathcal{W}}_{\phi_{\mathrm{old}}}(\cdot \mid \mathbf{s})$
\State $\mathbf{a}_i \gets \pi_{\mathrm{base}}(\mathbf{s}, \mathbf{w}_i)$ \Comment{no gradient; $K$ forward decodes}
\EndBox
\BeginBox[fill=white]
\LComment{\color{oursaccent} Verify in action space}
\State $r_i \gets r(\mathbf{a}_i;\mathbf{s})$ \Comment{the demonstration is the verifier, \cref{eq:verifier}}
\State $\hat{A}_i \gets (r_i - \bar{r}) / (\sigma_r + \delta)$ \Comment{group mean as baseline, \cref{eq:advantage}}
\EndBox
\BeginBox[fill=white]
\LComment{\color{oursaccent} Update the steering policy only}
\State Update {\color{oursaccent}$\phi$} on the clipped surrogate \cref{eq:grpo}, with $\boldsymbol{\sigma}_{\color{oursaccent}\phi}$ floored componentwise at $\sigma_{\min}$ in the forward pass
\EndBox
\EndWhile
\State \Return $\pi^{\mathcal{W}}_\phi$ \Comment{deploy: $\mathbf{w} \sim \pi^{\mathcal{W}}_\phi(\cdot\mid\mathbf{s})$, one decode $\mathbf{a} = \pi_{\mathrm{base}}(\mathbf{s},\mathbf{w})$}

\end{algorithmic}
\end{algorithm}

\paragraph{Steering policy.}
The network predicts the mean of a diagonal Gaussian. Its standard deviations
are learned separately, initialized at $0.5$ and clipped to be at least $0.25$ during training and deployment. Network architectures are listed
in \cref{app:simulation}.

\paragraph{Candidate Scoring.}
Each sampled noise is decoded into an action chunk and scored against the
expert chunk using \cref{eq:verifier}. For $H$ action steps and $A$ action
dimensions, we set $c=1/(HA)$ on LIBERO and OGBench and $c=1/H$ on Robomimic
and FurnitureBench. LIBERO compares actions after conversion to environment
coordinates. We standardize scores within each group using \cref{eq:advantage}
with $\delta=10^{-6}$. Groups with reward standard deviation below $10^{-4}$
contribute no gradient.

\paragraph{Policy Update.}
We use Adam as DS-GRPO's optimizer. Each simulation batch yields two steps on LIBERO and one on the other benchmarks. Noises, advantages, and old log-probabilities stay fixed until the next batch. We use PPO clip $0.2$, clamp log-ratios to
$[-20,20]$, and clip gradient norms at $1.0$. We use no reference policy or
KL penalty. Batch sizes and learning rates are detailed in \cref{tab:hparams}.

\subsection{Baseline and Ablation Implementations}
\label{app:baselines}

\paragraph{DSBC.}
DSBC \citep{tang2026improving} first inverts expert actions into noise labels,
then fits the steering policy to these labels by Gaussian negative
log-likelihood. Labels are computed using the end-point velocity to reverse each sampler step. On LIBERO they are computed and stored before training; on OGBench our implementation recomputes the labels of each batch when it is drawn, which gives the same labels because the inversion is deterministic and does not depend on the goal (\cref{app:compute}). The encoder and mean network
match DS-GRPO's; DSBC also predicts the standard deviation from the state. On LIBERO, labels are
extracted every $10$th frame, followed by $12{,}500$ Adam updates with batch
size $128$ and learning rate $10^{-4}$. OGBench uses the training settings in
\cref{tab:hparams}.

\paragraph{FlowDAgger.}
FlowDAgger \citep{murray2026flowdagger} finds noise labels with $5$ fixed-point
iterations per sampler step, then fits a deterministic steering policy by MSE.
For the clipped DPPO sampler, we start inversion from the policy's current
noise prediction and refine the result with $20$ Adam steps. Refinement uses
learning rate $0.01$, gradient-norm clip $1.0$, and an $\ell_2$ penalty of
weight $0.01$ that keeps the noise close to its starting point. We discard
labels whose decoded actions have MSE above $10^{-3}$ against the expert.
The policy is a three-layer MLP of width $2{,}048$ with output
$3\tanh(\cdot)$. On Robomimic \texttt{lift} and \texttt{can}, after $250$ collection steps it takes $500$ updates; on \texttt{square}, whose episodes are longer, $375$ collection steps and $750$ updates; on FurnitureBench, $88/125/125$ collection steps (\texttt{one\_leg}/\texttt{lamp}/\texttt{round\_table}) and one update per collected label ($5{,}632/8{,}000/8{,}000$). Updates use
batch size $256$ and learning rate $3\times10^{-4}$. Each collection step
executes one action chunk in every parallel environment.

\paragraph{DSRL.}
DSRL \citep{wagenmaker2025steering} learns from environment success rewards
without teacher labels. We use DSRL-NA on Robomimic and DSRL-SAC on
FurnitureBench. For DSRL-SAC, action magnitude is $1.0$, learning rate is
$3\times10^{-4}$, and the update-to-data ratio is $5$ per environment step.
Training starts with $1{,}250$ vectorized warm-up steps.

\paragraph{Best-of-$K$ and AWR.}
Both alternatives sample and score candidates as DS-GRPO does, but change
their training weights. Best-of-$K$ trains only on the highest-scoring
candidate; AWR gives every candidate a positive weight, with larger weights
for higher scores. In place of $\hat A_k$ in \cref{eq:grpo}, we use
\begin{equation}
    \omega_k^{\mathrm{Best}}=K\cdot\mathbf{1}[k=\arg\max_j\hat A_j],
    \qquad
    \omega_k^{\mathrm{AWR}}=
    K\,\frac{\exp(\hat A_k/\tau)}{\sum_j\exp(\hat A_j/\tau)},
    \qquad \tau=1.
    \label{eq:ablation-weights}
\end{equation}

\paragraph{Ablation Protocol.}
We use FurnitureBench \texttt{lamp} and \texttt{round\_table} for ablation. The group-size
ablation varies $K\in\{2,8,32,128\}$; the update-rule ablation fixes $K=16$
and changes only the optimization objective. Other training settings and hyperparameters are unchanged.

\begingroup
\setlength{\floatsep}{8pt plus 2pt minus 2pt}
\setlength{\textfloatsep}{12pt plus 2pt minus 2pt}
\captionsetup{skip=4pt}
\subsection{Simulation Experiment Details}
\label{app:simulation}
\label{app:hparams}
\label{app:libero}
\label{app:ogbench}
\label{app:dagger}

\paragraph{Base policies and datasets.}
We list configurations for simulation base policies, adaptation data and samplers in \Cref{tab:simulation-bases}. OGBench samples goals up to $50$ steps ahead for \texttt{cube-single} and \texttt{visual-cube-single}, and $100$ for \texttt{cube-double} and \texttt{scene}. For Online DAgger tasks, teachers are DPPO-fine-tuned policies: FurnitureBench uses $250$ iterations for \texttt{one\_leg} and $350$ for \texttt{lamp} and
\texttt{round\_table}.

\begin{table}[!htbp]
\centering
\caption{\small \textbf{Simulation base policies, adaptation data, and samplers.}}
\label{tab:simulation-bases}
\footnotesize
\setlength{\tabcolsep}{4pt}
\renewcommand{\arraystretch}{1.15}
\begin{tabular}{@{}>{\raggedright\arraybackslash}p{0.16\linewidth}>{\raggedright\arraybackslash}p{0.50\linewidth}>{\raggedright\arraybackslash}p{0.29\linewidth}@{}}
\toprule
Benchmark & Base policy and adaptation data & Sampler \\
\midrule
LIBERO-90 & Released $\pi_{0.5}$ \citep{pi05}, StarVLA \citep{community2026starvla}, and Fast-WAM \citep{yuan2026fast}, trained on the other LIBERO suites; adapted on successful demonstrations of each LIBERO-90 task. & $\pi_{0.5}$: Euler, $10$ steps \newline StarVLA: Euler, $4$ steps\newline Fast-WAM: Euler, $20$ steps \\
\addlinespace[3pt]
OGBench & Flow prior trained on the environment's \texttt{play} dataset without goals; steering uses the same data with goals added. & Euler, $10$ steps \\
\addlinespace[3pt]
Robomimic & Released DPPO BC checkpoints; labels from the corresponding DPPO fine-tuned teachers. & DDIM, $8$ steps \\
\addlinespace[3pt]
FurnitureBench & Released DPPO BC checkpoints; labels from the corresponding DPPO fine-tuned teachers. & DDIM, $100$ steps \\
\bottomrule
\end{tabular}
\end{table}

\paragraph{Steering architectures.}
LIBERO uses separate encoders for the base and wrist cameras, each producing
$50$ features through a Linear--LayerNorm--$\tanh$ layer. A three-layer,
width-$128$ MLP outputs the mean through $5\tanh(\cdot)$. For $\pi_{0.5}$ and
StarVLA, one $7$-dimensional noise vector is repeated across the action chunk;
Fast-WAM uses eight such vectors for eight temporal blocks. Unsteered noise
dimensions remain standard Gaussian. OGBench uses a three-layer, width-$512$
GELU MLP on the observation and goal, with output $3\tanh(\cdot)$; the visual
task first encodes each image into $128$ features. Robomimic and FurnitureBench
use a three-layer, width-$2{,}048$ MLP with $\tanh$ and layer normalization,
mapping the state to a mean for every noise dimension.

\paragraph{Training Hyperparameters.}
\Cref{tab:hparams} lists hyperparameters used for DS-GRPO training. Each batch contains the listed
number of states and $K$ candidates per state. For online DAgger, one collection step executes an action chunk in every parallel environment; each collection phase is followed by several policy updates. Baseline settings are in \cref{app:baselines}. 

\paragraph{Evaluation.} \Cref{tab:simulation-eval} lists the evaluation episodes, seeds, and
checkpoints used for the main results. Base policies are evaluated once per task except on FurnitureBench, where we average three evaluations of $512$ episodes each (\cref{app:base-teacher}). Adapted policies are evaluated for each training seed.

\begin{table}[!htbp]
\centering
\caption{\small \textbf{DS-GRPO simulation training configurations.} Shared numerical settings are given in \cref{app:impl}.}
\label{tab:hparams}
\footnotesize
\setlength{\tabcolsep}{3pt}
\renewcommand{\arraystretch}{1.12}
\begin{tabular}{@{}p{0.25\linewidth}p{0.165\linewidth}p{0.165\linewidth}p{0.165\linewidth}p{0.165\linewidth}@{}}
\toprule
 & LIBERO-90 & OGBench & Robomimic & FurnitureBench \\
\midrule
Group size $K$ & $8$ & $32$ & $16$ & $16$ \\
States per batch & $16$ & $512$ & $64$ & $64$ \\
Adam steps per batch & $2$ & $1$ & $1$ & $1$ \\
Batches per collection & --- & --- & $4$ & $64/91/91$ \\
Chunk-steps per collection & --- & --- & $75/75/100$ & $88/125/125$ \\
Learning rate & $3\times10^{-5}$ & $3\times10^{-4}$ & $10^{-5}$ & $3\times10^{-5}$ \\
Training budget & $2{,}000$ iterations & $100$k updates & $0.2/1.2/2.5$M env steps & $10$M env steps \\
Training seeds & $0,1$ & $1,2,3$ & $42,43,44$ & $42,43,44$ \\
\bottomrule
\end{tabular}
\par\smallskip
\begin{minipage}{\linewidth}\footnotesize
Task order: Robomimic \texttt{lift}/\texttt{can}/\texttt{square}; FurnitureBench
\texttt{one\_leg}/\texttt{lamp}/\texttt{round\_table}. \end{minipage}
\end{table}

\begin{table}[!htbp]
\centering
\caption{\small \textbf{Simulation evaluation protocols for the main results.}}
\label{tab:simulation-eval}
\footnotesize
\setlength{\tabcolsep}{4pt}
\renewcommand{\arraystretch}{1.15}
\begin{tabular}{@{}p{0.16\linewidth}p{0.24\linewidth}p{0.55\linewidth}@{}}
\toprule
Benchmark & Trials and eval seed & Checkpoint selection and aggregation \\
\midrule
LIBERO-90 & $50$ per task; seed $7$ & Final policy; average success over $89$ tasks, then over two training seeds. Fixed benchmark initial states. \\
OGBench & $50$ per goal; seed $7$ & Five evaluation goals; average over the $80$k, $90$k, and $100$k checkpoints and three training seeds. \\
Robomimic & $200$; seed $10007$ & Final evaluation within each task's budget, over three training seeds; held-out initial states. \\
FurnitureBench & $512$; seed $10007$ & $10$M-step results, averaged over three training seeds. \\
\bottomrule
\end{tabular}
\end{table}

\FloatBarrier
\Needspace{7\baselineskip}
\subsection{Details of Real-World Experiments}
\label{app:real}

\paragraph{Platform and tasks.}
We use a bimanual robot with dexterous Wuji hands for real-world experiments. We evaluate on two tasks: \texttt{Pick-and-Place} and \texttt{Peg-Insertion}; two further tasks with second-generation hands are described in \cref{app:real-new}. \texttt{Pick-and-Place} transfers a gum bottle into a basket with variable placement positions. For \texttt{Peg-Insertion}, the goal of the task is to transport the peg, initialized at a fixed position, into the peg base. The first task requires generalization across initial object positions, whereas the second demands high precision.

\paragraph{Base Policy and Human Intervention Data Collection.}
For both tasks, we fine-tune $\pi_{0.5}$ \citep{pi05} with teleoperation data to form our base policy. For \texttt{Pick-and-Place}, we collect $200$ teleoperation demonstrations, and for \texttt{Peg-Insertion}, we train on $100$ demonstrations. We then apply human interventions during base policy rollout to acquire adaptation data. For each task, a human intervenes when the base policy fails or is clearly about to take an erroneous action. In both tasks, we collect $40$ episodes of this intervention data, which is later used for diffusion steering training. The data was recorded at 30 Hz, including visual observations of \(640 \times 480\) RGB images from the overhead scene camera and two wrist cameras, 54-dimensional proprioceptive states, and 54-dimensional actions \((7\text{-DoF left arm} + 20\text{-DoF left hand} + 7\text{-DoF right arm} + 20\text{-DoF right hand})\).

\paragraph{Training Details.} The human intervention data is then used to train DSBC and DS-GRPO offline. The diffusion steering policy outputs a 54-dimensional noise vector, which is repeated across the 32-step action chunking horizon and denoised using 10 denoising steps. Training is done using a global batch size of 8 for 4 epochs. For DS-GRPO, we used 8 samples per observation and the Adam optimizer with a learning rate of \(3\times10^{-5}\). Training was performed on four NVIDIA A800 GPUs and took approximately 20 minutes to complete. Unlike DS-GRPO, DSBC did not sample action groups or apply PPO updates; all other training settings were held fixed.

\paragraph{Evaluation protocol.} We measure the steered policy's performance through success rate during policy rollout. Before every rollout, the robot was reset to the same initial joint configuration, which is the element-wise mean of the first-frame robot states across the training dataset. During evaluation, the policy executes the full action chunk horizon (32 steps) before running policy inference again to replan the next action chunk.

For \texttt{Pick-and-Place}, we randomly initialize the scene at five object locations and three basket locations within the training distribution, as illustrated in Fig.~\ref{fig:eval-placements}. Each of the 15 object–basket configurations was evaluated twice, yielding 30 trials per method. A \texttt{Pick-and-Place} trial is considered successful if and only if the object is placed inside the target basket and released by the gripper.

\begin{figure}[!htbp]
    \centering
    \includegraphics[width=0.85\linewidth]{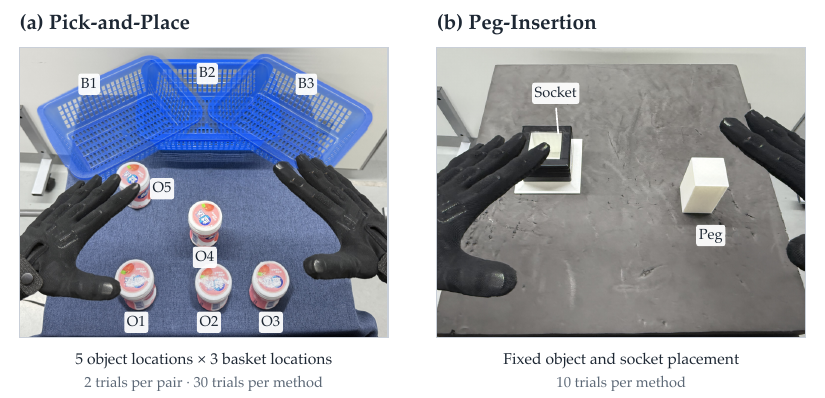}
    \caption{\textbf{Real-world evaluation setups.} Left: Overlay of five object locations (O1--O5) and three basket locations (B1--B3) for Pick-and-Place, with two trials per combination and 30 trials per method.  Right: the fixed Peg-Insertion configuration, evaluated over 10 trials per method.}
    \label{fig:eval-placements}
\end{figure}

For \texttt{Peg-Insertion}, we reset from the same configuration across all trials. We evaluate each method over 10 episodes. A \texttt{Peg-Insertion} trial is successful only if the peg is fully inserted into the peg base, with no gap between the peg and the peg base.

\FloatBarrier
\endgroup

\section{Additional Experimental Results}
\label{app:results}

\subsection{Ablation Learning Curves}
\label{app:ablation-curves}

\begin{figure}[!htbp]
    \centering    \includegraphics[width=0.7\linewidth]{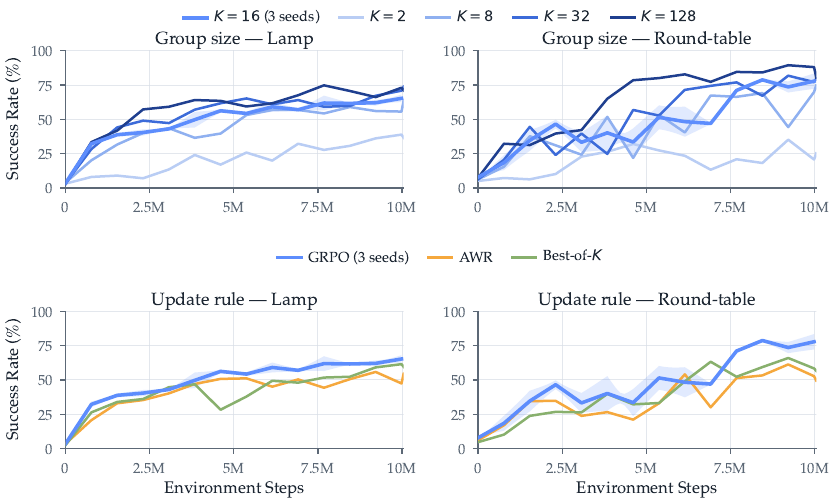}
    \caption{\small \textbf{Success Rate against Environment Steps for DS-GRPO Ablation Experiments.} \emph{Top:} Ablation on group size $K$; \emph{Bottom:} Ablation on the update rule at $K=16$.}
    \label{fig:ablation-curves}
\end{figure}

We report success rates against environment steps for the experiments in \cref{fig:ablations} in \Cref{fig:ablation-curves}. For the ablation on group size $K$, increasing group size $K$ generally improves learning efficiency and final performance. For the ablation on update rules, using DS-GRPO's signed-advantage optimization objective leads to better performance over most of training and at the final budget compared to the two objectives using only non-negative weights: Best-of-$K$ and AWR.

\clearpage
\subsection{Real-World Rollouts}
\label{app:real-rollouts}

\begin{figure}[h!]
    \centering
    \includegraphics[width=0.92\linewidth]{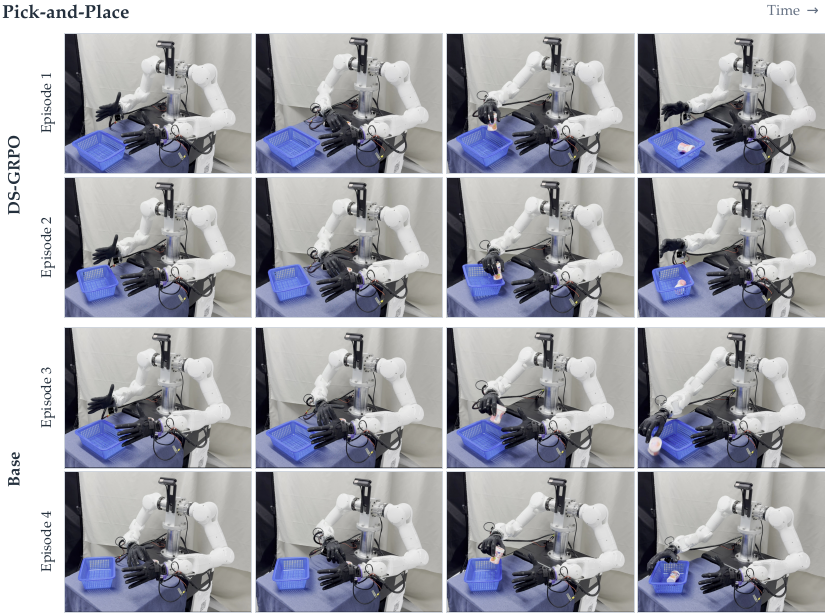}
    \caption{\small \textbf{Additional Pick-and-Place Rollouts.} Episodes 1--2 show successful transfers by DS-GRPO. Episodes 3--4 show a failed transfer and a successful transfer by the base policy, respectively.}
    \label{fig:rollouts-pnp}
\end{figure}

\begin{figure}[h!]
    \centering
    \includegraphics[width=0.92\linewidth]{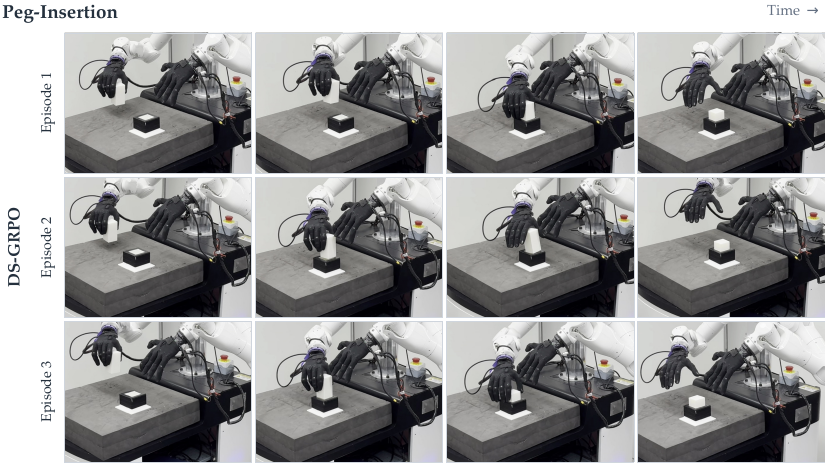}
    \caption{\small \textbf{Additional Peg-Insertion Rollouts.} Three rollout episodes of a policy steered via DS-GRPO, all of which ended successfully with the peg inside the peg base.}
    \label{fig:rollouts-peg}
\end{figure}

We provide additional real-world rollouts on the Wuji-hand platform in \cref{fig:rollouts-pnp,fig:rollouts-peg}. Each row shows four chronologically ordered frames from one episode, with non-uniform time intervals. These selected qualitative examples complement the aggregate success rates in \cref{tab:real}; training and evaluation details are provided in \cref{app:real}.

\begingroup
\subsection{Base and Teacher Policies in Online DAgger}
\label{app:base-teacher}

\Cref{tab:base-teacher} reports the success rates of the two fixed policies in the online DAgger experiments: the frozen base policy, sampled with initial noise $\mathcal{N}(\mathbf{0}, \mathbf{I})$, and the DPPO-fine-tuned teacher that labels the visited states. They are also drawn as reference lines in \cref{fig:robomimic,fig:furniture}. On Robomimic, both are evaluated with the protocol of \cref{tab:simulation-eval} ($200$ episodes, evaluation seed $10007$). On FurnitureBench, both are evaluated at the start of each of the three DS-GRPO training runs ($512$ episodes each), and we report the mean over runs. On every task the teacher succeeds in more than $90\%$ of episodes, so the gap between DS-GRPO and the teacher is the part of the teacher's behavior that steering the frozen base policy does not recover within the budget. On \texttt{lift}, the DS-GRPO and FlowDAgger curves start below the base policy because both steering policies are initialized with a narrower noise distribution than $\mathcal{N}(\mathbf{0}, \mathbf{I})$ (a scale of $0.5$ for DS-GRPO and a deterministic output for FlowDAgger), and the base policy on this task loses success as the noise scale shrinks (\cref{tab:temperature}). The same sensitivity is consistent with FlowDAgger ending below the base policy on \texttt{square} ($32.2\%$ against $52.5\%$): its deterministic noise policy is close to the base policy at a small noise scale, which reaches $37.5\%$ at $\sigma = 0.25$ on this task (\cref{tab:temperature}).

\begin{table}[!htbp]
\begingroup
\centering
\footnotesize
\caption{\small \textbf{Base and Teacher Success Rates (\%) in Online DAgger.} Success Rates of DSRL, FlowDAgger and DS-GRPO are the final success rates of these corresponding methods taken from \cref{tab:dagger}. Bold: highest of the three adaptation methods in each row.}
\label{tab:base-teacher}
\begin{tabular}{@{}llccccc@{}}
\toprule
Benchmark & Task & Base & Teacher & DSRL & FlowDAgger & DS-GRPO \\
\midrule
\multirow{3}{*}{Robomimic} & \texttt{lift} & 75.5 & 100.0 & \textbf{96.3} & 90.8 & 95.7 \\
 & \texttt{can} & 41.5 & 99.5 & 95.7 & 72.3 & \textbf{97.3} \\
 & \texttt{square} & 52.5 & 91.5 & \textbf{96.5} & 32.2 & 68.2 \\
\midrule
\multirow{3}{*}{FurnitureBench} & \texttt{one\_leg} & 41.0 & 97.1 & 37.7 & 61.0 & \textbf{91.0} \\
 & \texttt{lamp} & 3.2 & 93.5 & 3.5 & 16.8 & \textbf{61.9} \\
 & \texttt{round\_table} & 3.4 & 96.4 & 1.7 & 29.6 & \textbf{74.4} \\
\bottomrule
\end{tabular}
\par\endgroup
\end{table}
\par\endgroup

\begingroup
\subsection{Training-Free Noise-Temperature Baseline}
\label{app:temperature}

The DS-GRPO steering policy samples noise around a learned mean with a learned scale $\boldsymbol{\sigma}_\phi$ that is floored at $0.25$ (\cref{app:impl}). Part of its gain could therefore come from sampling the frozen base policy at a lower temperature rather than from the learned mean. We test this with a training-free baseline: the frozen base policy with initial noise drawn from $\mathcal{N}(\mathbf{0}, \sigma^2\mathbf{I})$ for $\sigma \in \{1, 0.5, 0.25\}$, evaluated with the protocols of \cref{tab:simulation-eval}.

\Cref{tab:temperature} shows that a lower temperature does not reproduce the gains of DS-GRPO. On OGBench, $\boldsymbol{\sigma}_\phi$ reaches its floor of $0.25$ early in training, yet the base policy at $\sigma = 0.25$ succeeds in at most $4.0\%$ of episodes. On Robomimic, where $\boldsymbol{\sigma}_\phi$ stays near $0.5$, a lower temperature helps on \texttt{can} ($41.5\% \to 69.5\%$), hurts on \texttt{lift}, leaves \texttt{square} nearly unchanged at $\sigma = 0.5$ and lowers it at $0.25$, and stays below DS-GRPO on every task. On FurnitureBench, $\sigma = 0.5$ and $0.25$ help on \texttt{one\_leg} ($41.0\% \to 52.5\%$ and $52.0\%$) and \texttt{round\_table} ($3.4\% \to 8.0\%$ and $9.0\%$) and leave \texttt{lamp} nearly unchanged, far below DS-GRPO's $91.0\%$, $74.4\%$ and $61.9\%$. A lower noise scale alone therefore does not explain the gain, which comes from the learned, state- and goal-dependent steering policy.

\begin{table}[!htbp]
\begingroup
\centering
\footnotesize
\caption{\small \textbf{Success Rate (\%) of the Frozen Base Policy at Lower Noise Scales.} The $\sigma = 1$ column on OGBench is the \texttt{GA-BC} column of \cref{tab:ogbench}; DS-GRPO is the policy from \cref{tab:ogbench,tab:dagger}. On FurnitureBench, each evaluation uses $512$ episodes. The $\sigma = 1$ column reports the three-run base policy mean from \cref{tab:base-teacher}, and re-evaluating $\sigma = 1$ alongside $\sigma = 0.5$ gives $44.5$, $2.9$ and $3.5$. Bold: highest in each row.}
\label{tab:temperature}
\begin{tabular}{@{}llcccc@{}}
\toprule
 & & \multicolumn{3}{c}{Frozen base policy} & \\
\cmidrule(lr){3-5}
Benchmark & Task & $\sigma = 1$ & $\sigma = 0.5$ & $\sigma = 0.25$ & DS-GRPO \\
\midrule
\multirow{4}{*}{OGBench} & \texttt{cube-single} & 10.4 & 8.0 & 3.6 & \textbf{93.4} \\
 & \texttt{cube-double} & 1.6 & 0.8 & 4.0 & \textbf{28.2} \\
 & \texttt{scene} & 2.4 & 2.0 & 0.0 & \textbf{42.6} \\
 & \texttt{visual-cube-single} & 4.0 & 0.4 & 1.6 & \textbf{91.4} \\
\midrule
\multirow{3}{*}{Robomimic} & \texttt{lift} & 75.5 & 35.5 & 12.5 & \textbf{95.7} \\
 & \texttt{can} & 41.5 & 69.5 & 47.5 & \textbf{97.3} \\
 & \texttt{square} & 52.5 & 51.5 & 37.5 & \textbf{68.2} \\
\midrule
\multirow{3}{*}{FurnitureBench} & \texttt{one\_leg} & 41.0 & 52.5 & 52.0 & \textbf{91.0} \\
 & \texttt{lamp} & 3.2 & 2.7 & 2.9 & \textbf{61.9} \\
 & \texttt{round\_table} & 3.4 & 8.0 & 9.0 & \textbf{74.4} \\
\bottomrule
\end{tabular}
\par\endgroup
\end{table}
\par\endgroup

\begingroup
\subsection{FlowDAgger Label Retention and Threshold Sensitivity}
\label{app:fd-retention}

FlowDAgger needs a noise label for every expert action, obtained by inverting the frozen sampler (\cref{app:baselines}). Because the DPPO samplers clamp their predictions to $\pm 1$ at every denoising step, an expert action need not have any preimage under the sampler, so we keep a label only if it decodes to within an MSE of $10^{-3}$ of the expert chunk. \Cref{tab:fd-retention} reports the fraction of labels kept in the runs of \cref{tab:dagger}. On Robomimic, about $90\%$ of the labels are kept on \texttt{lift} and \texttt{can} and $74\%$ on \texttt{square}, so the filter is unlikely to explain FlowDAgger's gap to DS-GRPO on these tasks. On FurnitureBench, retention is lower and rises during training (\texttt{lamp}: from $7\%$ to $26\%$; \texttt{round\_table}: from $37\%$ to $74\%$). Labels are queried at the states the current policy visits. Early in training, some teacher actions at these states may lie outside the range of the clamped sampler. The rise in retention is consistent with the learner visiting states closer to those visited by the teacher. The rejected labels decode to actions far from the teacher's (the batch $95$th percentile of the reconstruction MSE is $0.04$ to $0.10$ on \texttt{square} and FurnitureBench), so regressing on them would move the steering policy toward actions the teacher did not take. DS-GRPO needs no preimage and can score the decoded candidates at every visited state.

\begin{table}[!htbp]
\begingroup
\centering
\footnotesize
\caption{\small \textbf{Fraction (\%) of Inversion Labels Kept by FlowDAgger.} Runs of \cref{tab:dagger}; mean $\pm$ s.d.\ over three seeds of the per-iteration kept fraction up to the budget, and its mean over the first and last $10\%$ of training.}
\label{tab:fd-retention}
\begin{tabular}{@{}llccc@{}}
\toprule
Benchmark & Task & Kept & First $10\%$ & Last $10\%$ \\
\midrule
\multirow{3}{*}{Robomimic} & \texttt{lift} & $90.5 \pm 0.5$ & 89.9 & 89.8 \\
 & \texttt{can} & $90.2 \pm 0.1$ & 90.4 & 89.5 \\
 & \texttt{square} & $74.4 \pm 0.5$ & 77.1 & 74.1 \\
\midrule
\multirow{3}{*}{FurnitureBench} & \texttt{one\_leg} & $69.6 \pm 0.3$ & 64.2 & 72.1 \\
 & \texttt{lamp} & $18.4 \pm 0.1$ & 6.9 & 26.2 \\
 & \texttt{round\_table} & $61.3 \pm 0.9$ & 37.1 & 73.5 \\
\bottomrule
\end{tabular}
\par\endgroup
\end{table}

\paragraph{Inversion procedure.} The reference inversion of FlowDAgger assumes an unclamped sampler. Our inversion runs through the clamped chain and differs from the reference fixed-point iteration in two further ways (\cref{app:baselines}): the solver starts from the actor's current prediction, and the fixed-point solution is refined with $20$ Adam steps. \Cref{tab:fd-inversion} inverts the same teacher labels with each procedure on fixed sets of $6{,}000$ states per task, $2{,}000$ each from rollouts of the base policy, the teacher and the final FlowDAgger actor. Ignoring the clamp makes the solver diverge: the decoded actions miss the expert chunk by a median MSE of $4.5\times10^{2}$ on \texttt{can} and $8.8\times10^{16}$ on \texttt{square}, and loosening the threshold $100$-fold recovers almost no labels. Through the clamped chain, our procedure keeps about as many labels as the reference fixed-point iteration, and its kept fractions on these fixed states are within $5$ points of those observed during training (\cref{tab:fd-retention}).

\begin{table}[!htbp]
\begingroup
\centering
\footnotesize
\caption{\small \textbf{Labels Kept by Different Inversion Procedures.} The same teacher labels on fixed sets of $6{,}000$ states per task. $\le10^{-3}$, $\le10^{-1}$: fraction (\%) of labels whose decoded action is within that MSE of the expert chunk. MSE: median decoded-action MSE.}
\label{tab:fd-inversion}
\setlength{\tabcolsep}{3pt}\footnotesize
\begin{tabular}{@{}lcccccc@{}}
\toprule
 & \multicolumn{3}{c}{\texttt{can}} & \multicolumn{3}{c}{\texttt{square}} \\
\cmidrule(lr){2-4}\cmidrule(lr){5-7}
Inversion & $\le10^{-3}$ & $\le10^{-1}$ & MSE & $\le10^{-3}$ & $\le10^{-1}$ & MSE \\
\midrule
Reference, ignoring the clamp & 26.5 & 32.7 & $4.5{\times}10^{2}$ & 23.4 & 24.1 & $8.8{\times}10^{16}$ \\
Reference, clamped chain & 93.1 & 98.9 & $2.0{\times}10^{-4}$ & 72.7 & 93.2 & $3.4{\times}10^{-4}$ \\
Ours, clamped chain & 88.9 & 100.0 & $3.1{\times}10^{-4}$ & 77.0 & 97.0 & $3.8{\times}10^{-4}$ \\
\bottomrule
\end{tabular}
\par\endgroup
\end{table}

\paragraph{Sensitivity to the threshold.} We re-ran FlowDAgger on \texttt{square}, the Robomimic task with the lowest retention, with the threshold raised to $10^{-2}$ and $10^{-1}$ and with no filter, changing nothing else (\cref{tab:fd-threshold}). Raising the threshold keeps more labels, up to all of them, but changes success by at most $5.5$ points: FlowDAgger reaches $37.7\%$ without any filter, still far below DS-GRPO's $68.2\%$. The filter therefore does not explain FlowDAgger's gap to DS-GRPO on \texttt{square}.

\begin{table}[!htbp]
\begingroup
\centering
\footnotesize
\caption{\small \textbf{FlowDAgger on \texttt{square} with Different Label-Keep Thresholds.} Mean $\pm$ s.d.\ over three seeds of the kept fraction over training and of the final success rate (\cref{tab:dagger} protocol). The $10^{-3}$ row is the run of \cref{tab:dagger}; the other rows were run for this revision on different hardware.}
\label{tab:fd-threshold}
\begin{tabular}{@{}lcc@{}}
\toprule
Threshold on decoded-action MSE & Kept (\%) & Success (\%) \\
\midrule
$10^{-3}$ (\cref{tab:dagger}) & $74.4 \pm 0.5$ & $32.2 \pm 2.1$ \\
$10^{-2}$ & $88.5 \pm 1.0$ & $35.5 \pm 0.7$ \\
$10^{-1}$ & $96.0 \pm 0.3$ & $32.8 \pm 1.5$ \\
None & $100$ & $37.7 \pm 1.6$ \\
\midrule
DS-GRPO (\cref{tab:dagger}) & -- & $\mathbf{68.2} \pm 4.0$ \\
\bottomrule
\end{tabular}
\par\endgroup
\end{table}
\par\endgroup

\begingroup
\subsection{Backpropagating Through the Frozen Sampler}
\label{app:bptt}

When the sampler is differentiable, we can also minimize the action-space distance using a pathwise gradient. We call this baseline DS-BPTT. DS-BPTT and DS-GRPO use the same steering policy (mean network and global $\boldsymbol{\sigma}_\phi$ with the same initialization and floor), the same number of states per batch, $K$ candidates per state and the same number of Adam steps per batch, the same frozen sampler with the same number of denoising steps, the same action-space distance, budget, gradient clipping and evaluation protocol. Candidates are drawn by reparameterization, $\mathbf{w}_k = \boldsymbol{\mu}_\phi(s) + \boldsymbol{\sigma}_\phi \odot \boldsymbol{\epsilon}_k$, decoded with automatic differentiation through the whole denoising chain, and $\phi$ is updated by Adam on the mean distance of the decoded actions to the target action. The two methods also differ in how they weight the samples. DS-GRPO standardizes scores within each state's group (\cref{eq:advantage}), whereas DS-BPTT minimizes the unnormalized mean distance. We select DS-BPTT's learning rate on \texttt{cube-double} (seed $1$) from $\{10^{-4}, 3\cdot10^{-4}, 10^{-3}\}$ by the mean success of the last three checkpoints, fixed before the runs; $3\cdot10^{-4}$, DS-GRPO's own learning rate, is selected (success $21.3\%$, $22.4\%$ and $15.5\%$). On Robomimic we select from $\{3\cdot10^{-6}, 10^{-5}, 3\cdot10^{-5}\}$ on \texttt{can} (seed $42$) by final success; $3\cdot10^{-5}$ is selected (success $94.0\%$, $96.0\%$ and $98.5\%$). Seed $42$ is also one of the three seeds of \cref{tab:bptt}; without it, DS-BPTT's mean on \texttt{can} is $93.5\%$.

\Cref{tab:bptt} reports the results. On OGBench, DS-BPTT is below DS-GRPO on all three tasks, by $9.8$, $8.8$ and $3.6$ points, and on \texttt{cube-single} and \texttt{cube-double} every DS-GRPO seed is above every DS-BPTT seed. DS-BPTT matches DSBC on \texttt{cube-single} and \texttt{scene} and more than doubles it on \texttt{cube-double}. A lower training loss does not imply a higher success rate: across the learning-rate sweep the final action-space loss decreases from $0.029$ to $0.018$ as the learning rate increases, while success drops from $22.4\%$ to $15.5\%$. The DS-BPTT runs were made on different hardware from the DS-GRPO and DSBC runs of \cref{tab:ogbench}; a re-run of DS-GRPO on \texttt{cube-double} on the same hardware as DS-BPTT gives $31.8 \pm 1.3\%$, so the gap in \cref{tab:bptt} is not inflated by the hardware change. On Robomimic, the DPPO sampler clamps its prediction to $\pm 1$ at every denoising step, and a clamped entry passes no gradient to the noise. DS-BPTT is below DS-GRPO on all three tasks, by $1.9$, $2.1$ and $14.7$ points, and above FlowDAgger on all three. On \texttt{square} its seeds spread widely ($38.0\%$, $55.5\%$ and $67.0\%$). At the end of training, $21\%$, $0.8\%$ and $7.1\%$ of the action entries are clamped at the final denoising step on \texttt{lift}, \texttt{can} and \texttt{square} ($32\%$, $9\%$ and $6.7\%$ averaged over the eight steps). The gap is largest on \texttt{square}, where the clamped fraction is moderate, so clamping alone does not account for it.

On LIBERO we compare the two methods on $10$ of the $89$ tasks, drawn at random with a fixed seed before any run, with two seeds per method and $50$ evaluation trials per task. Both methods are trained and evaluated on the same hardware with the configuration of \cref{tab:libero}, so the DS-GRPO numbers here are new runs; those of \cref{tab:libero} are averages over all $89$ tasks. We check DS-BPTT's learning rate on one further task outside the subset: $10^{-5}$, $3\cdot10^{-5}$ and $10^{-4}$ give $0$, $2$ and $2$ successes in $50$ trials, so we keep DS-GRPO's learning rate $3\cdot10^{-5}$. \Cref{tab:bptt-libero} reports the results. Averaged over the subset, DS-GRPO reaches $57.9 \pm 1.1\%$ and DS-BPTT $54.1 \pm 0.5\%$, from $38.2\%$ for the base policy. Paired by task, the difference of $3.8$ points is not significant ($t = 1.24$, $n = 10$). Both methods lower the success rate on the three tasks where the base policy is above $95\%$. On this subset, DS-GRPO uses less memory and training time than DS-BPTT.

DS-BPTT also needs the activations of the whole denoising chain for the backward pass. \Cref{tab:bptt-memory} measures one update on LIBERO with $\pi_{0.5}$ ($10$ Euler steps) under the configuration of \cref{tab:libero} ($16$ states, $K = 8$, two Adam steps per batch, bfloat16). Without activation checkpointing, DS-BPTT does not fit on a $32$\,GB GPU even with $16$ candidates per batch. With checkpointing at every denoising step, it fits at the paper's batch of $128$ candidates. In the training runs of \cref{tab:bptt-libero}, DS-BPTT with checkpointing peaks at $28.9$\,GiB against $13.1$\,GiB for DS-GRPO as used for \cref{tab:libero} ($2.2\times$), and takes $5.37$\,s per iteration against $3.53$\,s ($1.5\times$). Both peaks are taken over whole runs; DS-GRPO reaches $13.1$\,GiB only while \texttt{torch.compile} autotunes the sampler in its first two iterations and stays at $7.2$\,GiB afterwards (\cref{app:compute}). DS-GRPO needs no backward pass through the sampler, so its peak memory is that of batched inference plus the steering policy, and it applies unchanged to samplers that are not differentiable.

\begin{table}[!htbp]
\begingroup
\centering
\footnotesize
\caption{\small \textbf{DS-BPTT versus DS-GRPO.} Success rate (\%), mean $\pm$ s.d.\ over three seeds, with the evaluation protocol of \cref{tab:ogbench,tab:dagger}. DS-GRPO and the regression baseline (DSBC on OGBench, FlowDAgger on Robomimic) are the runs of \cref{tab:ogbench,tab:dagger}.}
\label{tab:bptt}
\begin{tabular}{@{}llccc@{}}
\toprule
Benchmark & Task & Regression baseline & DS-BPTT & DS-GRPO \\
\midrule
\multirow{3}{*}{OGBench} & \texttt{cube-single} & $84.1 \pm 3.7$ & $83.6 \pm 3.4$ & $\mathbf{93.4} \pm 1.9$ \\
 & \texttt{cube-double} & $8.8 \pm 1.2$ & $19.4 \pm 2.8$ & $\mathbf{28.2} \pm 2.4$ \\
 & \texttt{scene} & $38.8 \pm 2.4$ & $39.0 \pm 2.7$ & $\mathbf{42.6} \pm 2.0$ \\
\midrule
\multirow{3}{*}{Robomimic} & \texttt{lift} & $90.8 \pm 3.7$ & $93.8 \pm 1.5$ & $\mathbf{95.7} \pm 1.5$ \\
 & \texttt{can} & $72.3 \pm 2.9$ & $95.2 \pm 2.4$ & $\mathbf{97.3} \pm 0.8$ \\
 & \texttt{square} & $32.2 \pm 2.1$ & $53.5 \pm 11.9$ & $\mathbf{68.2} \pm 4.0$ \\
\bottomrule
\end{tabular}
\par\endgroup
\end{table}

\begin{table}[!htbp]
\begingroup
\centering
\footnotesize
\caption{\small \textbf{DS-BPTT versus DS-GRPO on LIBERO with $\pi_{0.5}$.} Success rate over $50$ trials per task, averaged over two seeds, on $10$ tasks drawn at random. Both methods use the configuration of \cref{tab:libero} and the same hardware. The last row gives the mean over tasks $\pm$ s.d.\ over seeds. Bold: highest in each row.}
\label{tab:bptt-libero}
\begin{tabular}{@{}lccc@{}}
\toprule
Task & Base $\pi_{0.5}$ & DS-BPTT & DS-GRPO \\
\midrule
\texttt{wine} & $0.00$ & $\mathbf{0.05}$ & $\mathbf{0.05}$ \\
\texttt{stove} & $0.90$ & $\mathbf{0.99}$ & $0.95$ \\
\texttt{bowl-on-plate} & $0.00$ & $0.33$ & $\mathbf{0.34}$ \\
\texttt{book-front} & $0.00$ & $0.05$ & $\mathbf{0.18}$ \\
\texttt{chocolate} & $0.00$ & $0.19$ & $\mathbf{0.30}$ \\
\texttt{book-left} & $0.00$ & $\mathbf{0.63}$ & $0.61$ \\
\texttt{mug} & $\mathbf{0.98}$ & $0.93$ & $0.90$ \\
\texttt{butter} & $\mathbf{0.96}$ & $0.47$ & $0.72$ \\
\texttt{soup} & $\mathbf{0.98}$ & $0.96$ & $0.90$ \\
\texttt{bowl-in-cabinet} & $0.00$ & $0.81$ & $\mathbf{0.84}$ \\
\midrule
Mean (\%) & $38.2$ & $54.1 \pm 0.5$ & $\mathbf{57.9} \pm 1.1$ \\
\bottomrule
\end{tabular}
\par\endgroup
\end{table}

\begin{table}[!htbp]
\begingroup
\centering
\footnotesize
\caption{\small \textbf{Memory and Time of One Update on LIBERO with $\pi_{0.5}$.} $16$ states $\times$ $K$ candidates, two Adam steps per batch, bfloat16, frozen weights $7.0$\,GiB. Peak allocated memory and wall-clock time per Adam step on one RTX 5090 ($32$\,GB). Both methods encode each state's prefix once and share it across its $K$ candidates; the DS-GRPO implementation used for \cref{tab:libero} re-encodes the prefix for every candidate and peaks at $13.1$\,GiB during \texttt{torch.compile} warm-up ($7.2$\,GiB afterwards). OOM: out of memory. Without checkpointing, DS-BPTT also runs out of memory at $128$ candidates on an NVIDIA H200 ($141$\,GB); on that GPU it uses $31.7$, $55.9$ and $104.2$\,GiB at $16$, $32$ and $64$ candidates.}
\label{tab:bptt-memory}
\begin{tabular}{@{}lccc@{}}
\toprule
Method & Candidates per batch & Peak memory (GiB) & Time per step (s) \\
\midrule
DS-GRPO & $128$ & $9.9$ & $0.62$ \\
DS-BPTT & $16$ & OOM & -- \\
DS-BPTT & $128$ & OOM (also on $141$\,GB) & -- \\
DS-BPTT, checkpointed & $16$ & $9.8$ & $0.71$ \\
DS-BPTT, checkpointed & $128$ & $28.9$ & $2.67$ \\
\bottomrule
\end{tabular}
\par\endgroup
\end{table}
\par\endgroup

\begingroup
\subsection{Action-Space Distance and Task Success}
\label{app:mse-sr}

DS-GRPO scores each decoded action chunk by its squared distance to a single demonstrated chunk, which is a proxy for task success (\cref{sec:conclusion}). We relate the two on the three state-based OGBench tasks of \cref{tab:ogbench}. For each task we take $13$ trained policies: the frozen prior, DS-GRPO at $80\%$, $90\%$ and $100\%$ of training for each of its three seeds, and DSBC at the same three points. The DSBC checkpoints of \cref{tab:ogbench} were not kept, so we retrained one DSBC seed for this analysis; its success over the last three checkpoints is within one point of the original run with the same seed on every task. The held-out action MSE is the squared error between decoded and demonstrated chunks, averaged over the entries of the chunk in the normalized action space, over $8$ decoded chunks per query and over $20{,}000$ queries from the validation dataset, with goals drawn as in training. Every policy is sampled as deployed. Success is evaluated once per checkpoint with the protocol of \cref{tab:simulation-eval}; repeated evaluations of the same policy differ by a few points.

\Cref{fig:mse-sr} shows the result. On all three tasks, the ordering of action MSE (prior $>$ DSBC $>$ DS-GRPO) matches the ordering of success. The $13$ policies form three clusters: within each method, the MSE of the checkpoints differs by less than $1\%$, while their success varies by up to $9$ points. The rank correlation between negative MSE and success is therefore positive ($\rho = 0.64$, $0.54$ and $0.54$) but its $95\%$ bootstrap confidence interval includes zero. Action MSE orders the three methods consistently with success, but it does not resolve differences between checkpoints of one method, and we treat it as a proxy rather than a substitute for task success.

\begin{figure}[!htbp]
\begingroup
\centering
\includegraphics[width=0.95\linewidth]{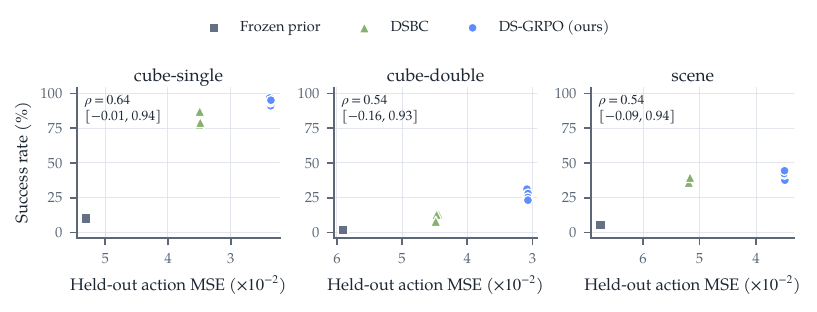}
\caption{\small \textbf{Held-Out Action MSE versus Success Rate on OGBench.} One point per policy ($13$ per task); the MSE axis is reversed, so lower MSE is to the right. Inset: Spearman $\rho$ between negative MSE and success, with a $95\%$ bootstrap confidence interval over policies ($10{,}000$ resamples).}
\label{fig:mse-sr}
\par\endgroup
\end{figure}
\par\endgroup

\begingroup
\subsection{Training Compute and Memory}
\label{app:compute}

DS-GRPO, DSBC and FlowDAgger are all lightweight ways to adapt a policy: each trains a small steering network over the initial noise of a frozen base policy instead of updating the base policy's weights. The efficiency we claim is relative to fine-tuning the backbone itself: DS-GRPO trains only the steering network, needs only forward passes of the base policy, and its memory stays at the level of inference, while full fine-tuning stores gradients and optimizer states for every weight of the backbone (\cref{tab:train-memory}). Among the noise-space methods, the costs are traded differently, and we compare them below.

We match the number of updates on OGBench and the number of environment steps in online DAgger. Neither measure accounts for DS-GRPO decoding $K$ candidates per state. Here we compare the methods by generator calls, i.e.\ forward passes of the frozen sampler's network on one sample (NFE), together with label preprocessing, floating-point operations, training time and peak GPU memory. On OGBench and Robomimic we measure each method with the training code of the main tables, instrumented to count generator calls and to synchronize the GPU around each part of an update, on one RTX 5090 with no other process on the GPU; per-run totals are projected from the measured cost per update or per environment step. Evaluation is excluded. \Cref{tab:compute} reports the results.

\paragraph{Offline: OGBench.} DS-GRPO decodes $32$ candidates for every state of an update, so it makes many more generator calls and floating-point operations than DSBC, whether DSBC inverts its labels for every batch, as in our runs, or once and caches them (\cref{tab:compute}); because the generator is a small network, the training time is similar. Our DSBC implementation on OGBench inverts each batch's labels when the batch is drawn instead of storing them (\cref{app:baselines}); the inversion is deterministic and does not depend on the goal, so caching gives the same labels at a lower cost. \Cref{fig:sr-nfe} plots success on \texttt{cube-double} against training iterations and against cumulative generator calls for $K \in \{2, 4, 8, 16, 32, 128\}$ (one seed). A larger $K$ learns faster per iteration but not per generator call, and it does not raise the final success on this task, unlike on lamp and round\_table (\cref{fig:ablations}); a smaller $K$ reaches the success of \cref{tab:ogbench} with a fraction of the generator calls, and DS-GRPO exceeds DSBC's final success with about an order of magnitude more calls than DSBC with cached labels at small $K$. Offline, DS-GRPO thus costs more generator calls than DSBC, and the $K = 32$ of \cref{tab:ogbench} spends more of them than this task needs.

\paragraph{Online DAgger: Robomimic.} On \texttt{square}, DS-GRPO decodes the generator fewer times per environment step than FlowDAgger, and none of its decodes need a backward pass, whereas most of FlowDAgger's do (the $20$-step refinement we use for the clamped sampler, \cref{app:baselines}); its floating-point operations are an order of magnitude lower, because FlowDAgger takes many more regression updates of a noise policy of the same size per environment step (\cref{tab:compute}). As run, with the per-state decode loop of \cref{tab:dagger}, DS-GRPO takes about $1.45\times$ the training time of FlowDAgger; decoding the candidates of all states in one call, which gives the same decodes, makes the times similar, since stepping the simulator takes most of the time, and DSRL, which decodes the generator far more often, takes several times longer. All DAgger methods peak below $0.3$\,GiB. Online, DS-GRPO is thus cheaper than FlowDAgger as we implement it in generator calls and floating-point operations, and its training time depends on the implementation of the decode.

\paragraph{Offline: LIBERO.} On LIBERO, DS-GRPO decodes $K$ candidates for every state of every iteration, against one inversion per labelled frame for DSBC, so it again makes far more generator calls, and a run with $\pi_{0.5}$ takes about two GPU-hours per task on one RTX 5090 (\cref{app:bptt}). What DS-GRPO needs in exchange is only forward access to the base policy. \Cref{tab:train-memory} compares its peak memory with fine-tuning the base policy, measured with the released weights of each backbone in bfloat16 on one NVIDIA H200 ($141$\,GB), so that every configuration fits. With all three backbones, DS-GRPO adds at most $7$\,GiB to the memory of deployment, apart from a short \texttt{torch.compile} warm-up (\cref{app:bptt}), and it fits on a $32$\,GB GPU. Full fine-tuning with AdamW stores gradients and two moments for every trained weight and needs at least two to four times the peak of DS-GRPO, so that for StarVLA and Fast-WAM it does not fit on a $32$\,GB GPU. DSBC's label inversion likewise runs the base policy forward only. Against fine-tuning the backbone, DS-GRPO thus trains within inference-level memory.

In summary, against fine-tuning the backbone, DS-GRPO needs only forward access to the base policy and inference-level memory. Among the noise-space methods, it spends more generator calls than DSBC in offline adaptation, most of which a smaller group size $K$ saves on \texttt{cube-double}, and fewer than FlowDAgger as we implement it in online DAgger, with no inversion and no backward pass through the sampler; with the reference fixed-point inversion, which keeps about as many labels (\cref{tab:fd-inversion}), FlowDAgger would need fewer generator calls than DS-GRPO.

\begin{table}[!htbp]
\begingroup
\centering
\footnotesize
\setlength{\tabcolsep}{3pt}
\caption{\small \textbf{Training Compute per Run.} OGBench \texttt{cube-double}: $100$k updates of $512$ states. Robomimic \texttt{square}: $2.5$M environment steps of online DAgger; full decodes of the generator per $1{,}000$ environment steps, including the learner's own actions during collection and excluding the $250$ teacher queries of the DAgger methods. Calls in parentheses need a backward pass. Training time is in GPU-hours on one RTX 5090 and includes environment stepping; peak memory is allocated GPU memory. Success is that of \cref{tab:ogbench,tab:bptt,tab:dagger}. $^{*}$As run, labels re-inverted for every batch; cached once, $1.0 \cdot 10^{7}$ NFE in $2$\,s. $^{\dagger}$Per-state decode loop used for \cref{tab:dagger}; $2.79$ GPU-hours with all candidates decoded in one call. Bold: highest success per benchmark.}
\label{tab:compute}
\begin{tabular}{@{}llccccc@{}}
\toprule
Benchmark & Method & Generator calls & FLOPs & Time (GPU-h) & Memory (GiB) & Success (\%) \\
\midrule
\multirow{3}{*}{\shortstack[l]{OGBench\\(NFE/run)}} & DSBC & $5.1 \cdot 10^{8}$ $(0)^{*}$ & $7.6 \cdot 10^{14}$ & $0.23$ & $0.08$ & $8.8$ \\
 & DS-BPTT & $1.6 \cdot 10^{10}$ $(1.6 \cdot 10^{10})$ & $3.7 \cdot 10^{16}$ & $0.38$ & $1.09$ & $19.4$ \\
 & DS-GRPO & $1.6 \cdot 10^{10}$ $(0)$ & $1.9 \cdot 10^{16}$ & $0.30$--$0.33$ & $0.16$ & $\mathbf{28.2}$ \\
\midrule
\multirow{4}{*}{\shortstack[l]{Robomimic\\(decodes per\\$10^3$ steps)}} & DSRL & $4.8 \cdot 10^{5}$ $(0)$ & $3.4 \cdot 10^{17}$ & $17.5$ & $0.80$ & $\mathbf{96.5}$ \\
 & FlowDAgger & $7{,}000$ $(5{,}000)$ & $5.2 \cdot 10^{15}$ & $2.75$ & $0.25$ & $32.2$ \\
 & DS-BPTT & $2{,}810$ $(2{,}560)$ & $5.4 \cdot 10^{14}$ & $2.83$ & $0.26$ & $53.5$ \\
 & DS-GRPO & $2{,}810$ $(0)$ & $3.2 \cdot 10^{14}$ & $3.99^{\dagger}$ & $0.25$ & $68.2$ \\
\bottomrule
\end{tabular}
\par\endgroup
\end{table}

\begin{table}[!htbp]
\begingroup
\centering
\footnotesize
\caption{\small \textbf{Peak Training Memory on LIBERO.} Peak allocated GPU memory (GiB) with the released weights in bfloat16 on one NVIDIA H200. Deployment: one action query. DS-GRPO: the configuration of \cref{tab:libero} ($16$ states $\times$ $K = 8$, two Adam steps per batch) after \texttt{torch.compile} warm-up, decoded in batches of $48$, $128$ and $16$ as in our runs ($\pi_{0.5}$: $13.1$ during warm-up, lowered to $9.0$ or $8.0$ by decoding in batches of $16$ or $8$ at $1.24\times$ or $1.41\times$ the time per iteration; StarVLA: $16.6$ in batches of $16$). With gradient checkpointing, the peak of full fine-tuning is set by the optimizer step and changes by less than $1.4$\,GiB between batch sizes $1$ and $16$. Full fine-tuning: all weights of $\pi_{0.5}$ and StarVLA, and the video and action transformers of Fast-WAM ($6.0$B parameters, as in its own trainer), trained with AdamW on the model's own training loss; per-tensor: AdamW without PyTorch's multi-tensor implementation. Fast-WAM keeps its $10.6$\,GiB text encoder resident in deployment and DS-GRPO, as deployed, and uses cached text embeddings in full fine-tuning, as its trainer does. $^{\dagger}$Does not fit on a $32$\,GB RTX 5090.}
\label{tab:train-memory}
\begin{tabular}{@{}lccc@{}}
\toprule
 & $\pi_{0.5}$ & StarVLA & Fast-WAM \\
\midrule
Deployment (batch $1$) & $7.0$ & $14.8$ & $23.3$ \\
DS-GRPO & $7.2$ & $21.7$ & $23.7$ \\
Full fine-tuning, batch $1$, checkpointed & $32.2^{\dagger}$ & $73.0^{\dagger}$ & $57.5^{\dagger}$ \\
\quad per-tensor AdamW & $27.9$ & $59.8^{\dagger}$ & $46.5^{\dagger}$ \\
Full fine-tuning, batch $8$, not checkpointed & $57.9^{\dagger}$ & $77.8^{\dagger}$ & $91.6^{\dagger}$ \\
\bottomrule
\end{tabular}
\par\endgroup
\end{table}

\begin{figure}[!htbp]
\begingroup
\centering
\includegraphics[width=0.95\linewidth]{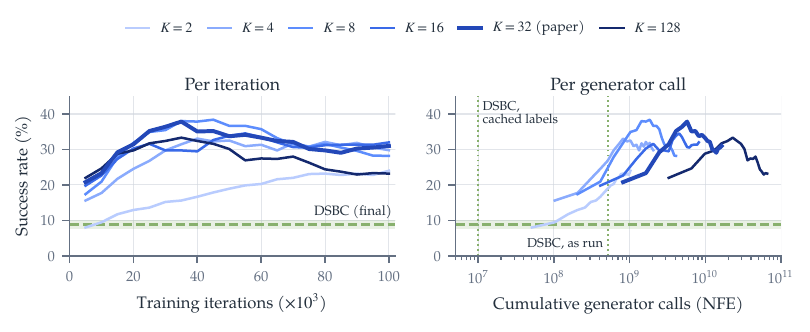}
\caption{\small \textbf{Success versus Training Iterations and Generator Calls on OGBench \texttt{cube-double}.} DS-GRPO with group size $K$ (seed $1$; $3$-checkpoint moving average of single evaluations). Green: DSBC's final success in \cref{tab:ogbench} (mean $\pm$ s.d.\ over three seeds); dotted lines: DSBC's generator calls with cached labels and as run.}
\label{fig:sr-nfe}
\par\endgroup
\end{figure}
\par\endgroup

\clearpage
\begingroup
\subsection{Group Baseline, Clipping and Updates per Batch}
\label{app:update-rule}

With one Adam step per batch, as on OGBench, Robomimic and FurnitureBench (\cref{tab:hparams}), the update is taken at $\phi = \phi_{\mathrm{old}}$, so $\rho_i(\phi) = 1$, the clip in \cref{eq:grpo} is inactive, and the gradient of \cref{eq:grpo} is $\mathbb{E}_{\mathbf{s}}\,\frac{1}{K}\sum_{i} \hat{A}_i \nabla_\phi \log \pi^{\mathcal{W}}_\phi(\mathbf{w}_i \mid \mathbf{s})$: REINFORCE with the group-normalized advantage of \cref{eq:advantage}. This is also the setting of the original GRPO, which takes a single policy update after each exploration stage \citep{shao2024deepseekmath}. We ablate the group baseline, the clip and the number of Adam steps per batch, with three seeds on RTX 5090 GPUs; re-runs of DS-GRPO on the same hardware are close to \cref{tab:ogbench,tab:dagger} (\texttt{cube-double} $31.8$ vs.\ $28.2\%$, \texttt{can} $97.7$ vs.\ $97.3\%$, \texttt{square} $65.7$ vs.\ $68.2\%$). In our runs, removing the clip at one step per batch gives bit-identical weights, so with one step the clip has no effect.

\paragraph{Group baseline.} We replace the per-state normalization of \cref{eq:advantage} by a single mean and standard deviation over all states and candidates of the batch, i.e.\ normalized REINFORCE with a batch baseline, and change nothing else. Success drops by about half on \texttt{cube-double} and by ten points on \texttt{can} (\cref{tab:update-rule}), and the steering policy moves less per update. The $K$ candidates of a state share the state and the demonstration, so their mean score is a Monte Carlo estimate of the value of that state, and the group-normalized advantage compares candidates only with others for the same state; a batch baseline leaves the differences in difficulty between states in the advantage. The per-state normalization (centering and scaling within each group) is thus, up to the caveats below, what the GRPO formulation adds to REINFORCE here, and it removes the need for a learned critic. Since the batch baseline also moves the policy less per update, part of the gap may come from a smaller effective step size; we did not re-tune the learning rate for this arm. The ablation also changes centering and scaling together, so it does not separate their effects.

\paragraph{Clipping.} The clip becomes active only when a batch is reused for $E > 1$ Adam steps, since $\rho_i$ then departs from $1$ after the first step. On \texttt{square} with $E = 4$ (\cref{tab:clip-square}), the clip keeps the change of the steering policy per batch smaller, and the clipped run is ahead at all four pre-registered matched numbers of environment steps but ends lower. The clip thus keeps the updates small and may speed up early learning when a batch is reused (not significant with three seeds), but it does not improve the final success.

\paragraph{Adam steps per batch.} \Cref{tab:epochs-square} compares $E \in \{1, 2, 4\}$ with the clip on \texttt{square}, with the arms, seeds and analysis fixed in writing before the runs. $E = 4$ leads at all four matched numbers of environment steps, with every seed above every $E = 1$ seed at $0.96$M steps; it then stays near $60\%$ while $E = 1$ keeps improving and ends highest. With three seeds, none of these differences is significant at the $5\%$ level. Reusing a batch for several clipped steps can thus speed up early learning, but it does not raise the final success, so we use one step per batch on all simulation benchmarks except LIBERO; on LIBERO (\cref{tab:hparams}) and on the real-world tasks of \cref{app:real-new} we use two and have not ablated this choice.

\begin{table}[!htbp]
\begingroup
\centering
\footnotesize
\setlength{\tabcolsep}{4pt}
\caption{\small \textbf{Group Baseline versus Batch Baseline.} Success (\%, mean $\pm$ s.d.\ over three seeds; \texttt{cube-double}: last three checkpoints, \texttt{can}: final evaluation at $1.2$M environment steps), one Adam step per batch. Bold: higher success. Batch baseline: one mean and standard deviation over all states and candidates of the batch. KL: $\mathrm{KL}(\pi_{\phi_{\mathrm{old}}} \,\|\, \pi_{\phi})$ per noise dimension after the update of a batch.}
\label{tab:update-rule}
\begin{tabular}{@{}lcccc@{}}
\toprule
 & \multicolumn{2}{c}{\texttt{cube-double}} & \multicolumn{2}{c}{\texttt{can}} \\
\cmidrule(lr){2-3}\cmidrule(l){4-5}
Advantage baseline & Success & KL & Success & KL \\
\midrule
Per state (DS-GRPO) & $\mathbf{31.8} \pm 1.3$ & $6.0 \cdot 10^{-4}$ & $\mathbf{97.7} \pm 0.8$ & $5.1 \cdot 10^{-4}$ \\
Batch (normalized REINFORCE) & $16.3 \pm 0.9$ & $2.4 \cdot 10^{-4}$ & $87.0 \pm 7.9$ & $4.1 \cdot 10^{-5}$ \\
\bottomrule
\end{tabular}
\par\endgroup
\end{table}

\begin{table}[!htbp]
\begingroup
\centering
\footnotesize
\setlength{\tabcolsep}{3pt}
\caption{\small \textbf{Clipping with Four Adam Steps per Batch on Robomimic \texttt{square}.} Success (\%, mean $\pm$ s.d.\ over seeds $42$--$44$, $200$ episodes per evaluation) at the evaluations nearest to the pre-registered $0.5$, $1$, $1.5$ and $2$M environment steps and at the end of the $2.5$M-step budget. Clipped: share of candidates whose gradient the clip at $\varepsilon = 0.2$ removes, averaged over training (without the clip, the share it would remove). KL as in \cref{tab:update-rule}. Bold: higher success in each column.}
\label{tab:clip-square}
\begin{tabular}{@{}lcccccccc@{}}
\toprule
$E = 4$ & $0.48$M & $0.96$M & $1.54$M & $2.02$M & Final & Clipped & KL \\
\midrule
With clip & $\mathbf{60.0} \pm 2.4$ & $\mathbf{63.5} \pm 4.1$ & $\mathbf{59.8} \pm 0.8$ & $\mathbf{60.3} \pm 13.3$ & $59.7 \pm 0.6$ & $11.4\%$ & $1.2 \cdot 10^{-3}$ \\
Without clip & $54.7 \pm 4.9$ & $54.2 \pm 9.6$ & $52.8 \pm 0.6$ & $56.5 \pm 10.6$ & $\mathbf{67.5} \pm 7.4$ & $13.0\%$ & $4.0 \cdot 10^{-3}$ \\
\bottomrule
\end{tabular}
\par\endgroup
\end{table}

\begin{table}[!htbp]
\begingroup
\centering
\footnotesize
\setlength{\tabcolsep}{3pt}
\caption{\small \textbf{Adam Steps per Batch on Robomimic \texttt{square}.} With the clip; success (\%, mean $\pm$ s.d.\ over seeds $42$--$44$, $200$ episodes per evaluation) at the evaluations nearest to the pre-registered $0.5$, $1$, $1.5$ and $2$M environment steps and at the end of the $2.5$M-step budget; clipped share and KL as in \cref{tab:clip-square}. Bold: highest, underlined: second-highest success in each column. Final success per seed: $E = 1$: $59.5$, $74.5$, $63.0$; $E = 2$: $59.5$, $76.0$, $59.5$; $E = 4$: $59.0$, $60.5$, $59.5$.}
\label{tab:epochs-square}
\begin{tabular}{@{}lccccccc@{}}
\toprule
$E$ & $0.48$M & $0.96$M & $1.54$M & $2.02$M & Final & Clipped & KL \\
\midrule
$1$ & $\underline{57.2} \pm 8.6$ & $54.5 \pm 1.2$ & $52.8 \pm 5.7$ & $58.0 \pm 11.0$ & $\mathbf{65.7} \pm 6.4$ & $0$ & $2.2 \cdot 10^{-4}$ \\
$2$ & $53.5 \pm 4.3$ & $\underline{55.2} \pm 3.3$ & $\underline{59.0} \pm 7.9$ & $\underline{58.7} \pm 8.6$ & $\underline{65.0} \pm 7.8$ & $1.8\%$ & $6.2 \cdot 10^{-4}$ \\
$4$ & $\mathbf{60.0} \pm 2.4$ & $\mathbf{63.5} \pm 4.1$ & $\mathbf{59.8} \pm 0.8$ & $\mathbf{60.3} \pm 13.3$ & $59.7 \pm 0.6$ & $11.4\%$ & $1.2 \cdot 10^{-3}$ \\
\bottomrule
\end{tabular}
\par\endgroup
\end{table}
\par\endgroup

\begingroup
\subsection{Additional Real-World Tasks and Uncertainty}
\label{app:real-new}

\paragraph{Tasks and training.} On the same bimanual platform as \cref{app:real}, now with second-generation Wuji hands, we add two tasks: \texttt{Place-Plate}, which picks up a plate and places it at its target location, and \texttt{Screw-Lightbulb}, which screws a light bulb into its socket. For each task, the base policy is $\pi_{0.5}$ fully fine-tuned on $200$ teleoperated demonstrations for $5$ epochs (global batch $64$, action chunks of $50$ steps over the $54$-dimensional action space). We then collect $50$ new teleoperated demonstrations per task and train DSBC and DS-GRPO on them offline, with the base policy frozen. Both methods train for exactly $4$ epochs with batch size $8$ on one GPU, use the overhead and both wrist cameras at $84 \times 84$ pixels, and output a $54$-dimensional noise that is repeated over the $50$-step chunk and decoded with $10$ denoising steps. DSBC regresses on noise labels inverted from every $10$th frame by Gaussian negative log-likelihood (learning rate $10^{-4}$). DS-GRPO samples $K = 8$ candidates for every $20$th frame, scores them by the action MSE to the demonstrated chunk, and takes two Adam steps per batch with clip $0.2$ (learning rate $3 \cdot 10^{-5}$, $\boldsymbol{\sigma}$ initialized at $0.5$ with floor $0.25$). At deployment, the initial noise is sampled from the learned steering distribution. Each steering policy is trained once (one seed), and each method is evaluated in $30$ trials per task.

\paragraph{Evaluation protocol.} Every trial starts from the same fixed object placement, with the robot reset to the same initial configuration, so these trials measure how reliably each policy solves one configuration rather than generalization across configurations. A \texttt{Place-Plate} trial succeeds if the plate rests stably upright in the rack, leaning against its high side with its lower edge against the base of the low side. A \texttt{Screw-Lightbulb} trial succeeds if the bulb lights up and stays lit after the hand releases it. The $30$ trials of each method were run as one block rather than interleaved across methods, so drift during the evaluation session is not controlled.

\paragraph{Results and uncertainty.} \Cref{tab:real-ci} reports all four real-world tasks with Wilson $95\%$ confidence intervals and two-sided Fisher exact tests. DS-GRPO has the highest success on every task. Per task, its difference to DSBC is not significant at the $5\%$ level ($p = 0.067$ on \texttt{Place-Plate}, $0.21$ on \texttt{Screw-Lightbulb}). Pooled over the two second-generation tasks with an exact test stratified by task, which we did not fix before the evaluation, DS-GRPO exceeds DSBC ($p = 0.016$) and the base policy ($p < 0.001$); pooled over all four tasks, the test against DSBC also gives $p = 0.016$. DSBC does not differ significantly from the base policy on either second-generation task. The direction of the difference is thus the same on all four tasks, while the advantage on any single task remains within the uncertainty of $10$ to $30$ trials. \Cref{fig:real-rollouts-new} shows rollouts of the three policies on both tasks.

\clearpage
\begin{table}[!htbp]
\begingroup
\centering
\footnotesize
\setlength{\tabcolsep}{2.8pt}
\caption{\small \textbf{Real-World Success with Uncertainty.} Successes out of trials, with the Wilson $95\%$ confidence interval of the success rate (\%; rates in \cref{tab:real}). $p$: two-sided Fisher exact test of DS-GRPO against DSBC and against the base policy. The first two tasks (first-generation hands) adapt from $40$ human-intervention episodes; the last two (second-generation hands) adapt from $50$ new demonstrations. Bold: most successes in each row.}
\label{tab:real-ci}
\begin{tabular}{@{}lccccc@{}}
\toprule
Task & Base & DSBC & DS-GRPO & $p$ vs.\ DSBC & $p$ vs.\ base \\
\midrule
\texttt{Pick-and-Place} & $11/30$ [$21.9$, $54.5$] & $13/30$ [$27.4$, $60.8$] & $\mathbf{16/30}$ [$36.1$, $69.8$] & $0.61$ & $0.30$ \\
\texttt{Peg-Insertion} & $2/10$ [$5.7$, $51.0$] & $7/10$ [$39.7$, $89.2$] & $\mathbf{8/10}$ [$49.0$, $94.3$] & $1.00$ & $0.023$ \\
\texttt{Place-Plate} & $6/30$ [$9.5$, $37.3$] & $9/30$ [$16.7$, $47.9$] & $\mathbf{17/30}$ [$39.2$, $72.6$] & $0.067$ & $0.007$ \\
\texttt{Screw-Lightbulb} & $3/30$ [$3.5$, $25.6$] & $4/30$ [$5.3$, $29.7$] & $\mathbf{9/30}$ [$16.7$, $47.9$] & $0.21$ & $0.10$ \\
\bottomrule
\end{tabular}
\par\endgroup
\end{table}

\begin{figure}[!htbp]
\begingroup
\centering
\includegraphics[width=\linewidth]{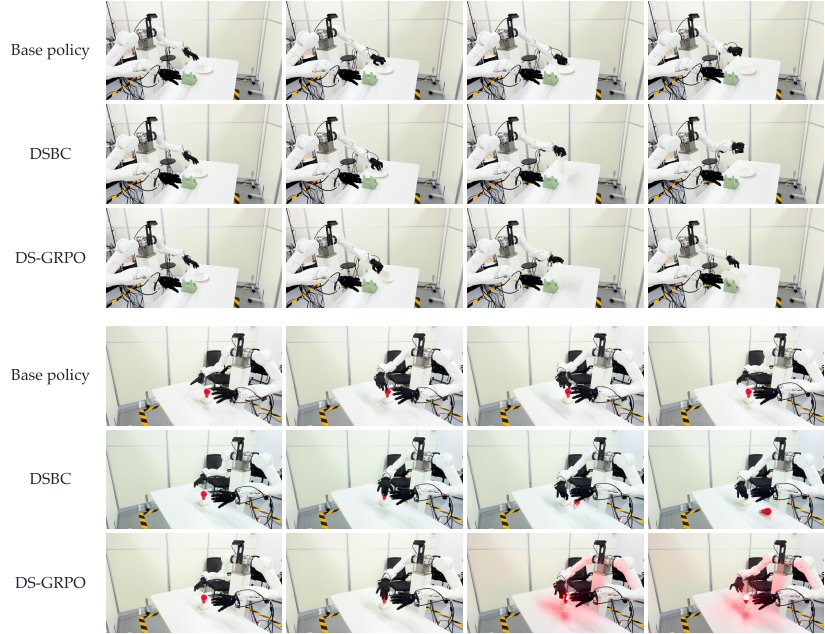}
\caption{\small \textbf{Rollouts on the Two Additional Real-World Tasks.} \texttt{Place-Plate} (top three rows) and \texttt{Screw-Lightbulb} (bottom three rows); one rollout each of the base policy, DSBC and DS-GRPO, with frames in chronological order.}
\label{fig:real-rollouts-new}
\par\endgroup
\end{figure}
\par\endgroup

\end{document}